\pdfoutput=1
\documentclass[11pt, a4paper, logo, copyright, nonumbering]{xiaomi}

\usepackage[numbers, sort&compress, square]{natbib}
\usepackage{dblfloatfix}
\usepackage[normalem]{ulem}
\usepackage{caption}
\usepackage{dramatist}
\usepackage{xspace}
\usepackage{pifont} 
\usepackage{multirow}
\usepackage{tcolorbox}
\usepackage{xltabular}
\usepackage{longtable}
\usepackage{hyperref}
\usepackage{wrapfig}

\usepackage{amsfonts}
\usepackage{amsmath}
\usepackage{amssymb}
\usepackage{lineno}
\usepackage{multirow}
\usepackage{adjustbox}

\usepackage[bottom]{footmisc}

\usepackage{CJKutf8}
\usepackage{setspace}
\usepackage{makecell}
\usepackage{graphicx}
\usepackage{subcaption}
\usepackage{multicol} 

\usepackage[utf8]{inputenc} 
\usepackage[T1]{fontenc}    
\usepackage{hyperref}

\usepackage{algorithm}
\usepackage{algpseudocode}
\algrenewcommand\algorithmicrequire{\textbf{Input:}}
\algrenewcommand\algorithmicensure{\textbf{Output:}}

\makeatletter
\newcommand{\flushpendingfloats}{\par\begingroup\let\@elt\relax
  \edef\@tempa{\@deferlist\@dbldeferlist}%
  \ifx\@tempa\@empty\else\clearpage\fi\endgroup}
\makeatother
\usepackage[capitalize]{cleveref}
\crefname{section}{Sec.}{Secs.}
\Crefname{section}{Section}{Sections}
\Crefname{table}{Table}{Tables}
\crefname{table}{Tab.}{Tabs.}
\usepackage{url}            
\usepackage{booktabs}       
\usepackage{amsfonts}       
\usepackage{nicefrac}       
\usepackage{microtype}      
\usepackage{xcolor}         
\usepackage{colortbl}
\usepackage{tcolorbox}
\usepackage{xspace}
\definecolor{BrickRed}{rgb}{.72,0,0}
\definecolor{darkgreen}{rgb}{0.0, 0.5, 0.0}
\definecolor{ForestGreen}{RGB}{34,139,34}
\definecolor{LakeBlue}{RGB}{0,61,153}
\definecolor{MiOrange}{RGB}{255,225,204}
\definecolor{OursBlue}{RGB}{230,247,253}
\definecolor{Hex}{RGB}{225,213,231}
\definecolor{LinkText}{RGB}{24,30,45}

\hypersetup{
    colorlinks=true,
    allcolors=LakeBlue
}

\title{\centering KinePart: Self-Discovered Kinematic Part States \\ for 4D Controllable Video World Models}

\titlerunning{KinePart}

\author{
  Quanhui Tang\textsuperscript{1,2*},
  Daiguo Zhou\textsuperscript{2*},
  Peng Zhang\textsuperscript{2$\ddagger$},
  Fei Wang\textsuperscript{2},
  Jian Luan\textsuperscript{2},
  Siyu Zhu\textsuperscript{1$\dagger$}
}
\institute{
\textsuperscript{1}Fudan University\quad
\textsuperscript{2}MiLM Plus, Xiaomi Inc.
}

\newcommand{\iconinline}[2][1.20em]{\raisebox{-0.20\height}{\includegraphics[height=#1]{#2}}}
\projectlinks{%
  {\fontsize{10.5}{12}\selectfont
    \href{https://qhtang21.github.io/KinePart-page/}{\color{LinkText}\iconinline[1.22em]{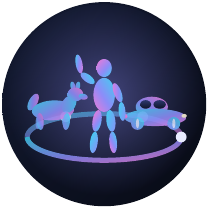}\hspace{0.35em}Project Page}%
  }%
}

\begin{document}

\begin{abstract}
Video world models require precise, 
disentangled 3D control over both camera ego-motion and dynamic foreground objects. 
However, existing 3D-aware frameworks typically represent each object as a single monolithic proxy, leaving fine-grained articulated motion to the generative prior, while point-based and parametric alternatives either lack compact part-level handles or remain restricted to specific categories. 
To bridge this gap, we introduce \textbf{KinePart}, 
a video world model for part-level 4D control that jointly directs camera trajectories and articulated part dynamics from a reference image. 
At the core of our approach is the \textbf{Kinematic Part State (KPS)}, 
a compact representation pairing a static background point cloud with oriented part ellipsoids governed by continuous-time $\mathrm{SE}(3)$ trajectories in a shared world frame. 
Given monocular videos, 
we discover category-agnostic, piecewise-rigid parts by partitioning 3D point tracks via motion-rigidity spectral clustering, 
and parameterize each part trajectory with a dual polynomial--Fourier basis to suppress tracking jitter and interpolate occlusions. 
Using canonical principal-axis color coding to resolve axial rotational ambiguities, we then project the KPS into pixel-aligned RGB, depth, and mask control maps, which are passed to a frozen video diffusion backbone through a lightweight adapter.
This explicit formulation naturally supports training-free part-level edits, 
including motion freezing, amplification, and temporal retiming. 
To facilitate scalable training and benchmarking, we build an automated monocular annotation pipeline and curate \textbf{KineParts-106K}, 
a dataset of 106.5K real-world video clips annotated with captions and 4D part trajectories. 
Extensive experiments show that KinePart achieves an FVD of 28.8 and reduces endpoint tracking error by 65.4\% and 67.2\% relative to 4Director and VerseCrafter, respectively, 
while preserving object identity and camera fidelity.
\end{abstract}

\maketitle

{\let\thefootnote\relax\footnotetext{\textsuperscript{*}Equal Contribution.\quad \textsuperscript{$\dagger$}Corresponding Author.\quad \textsuperscript{$\ddagger$}Project Lead.}}

\begin{figure*}[t]
  \centering
  \includegraphics[width=\linewidth]{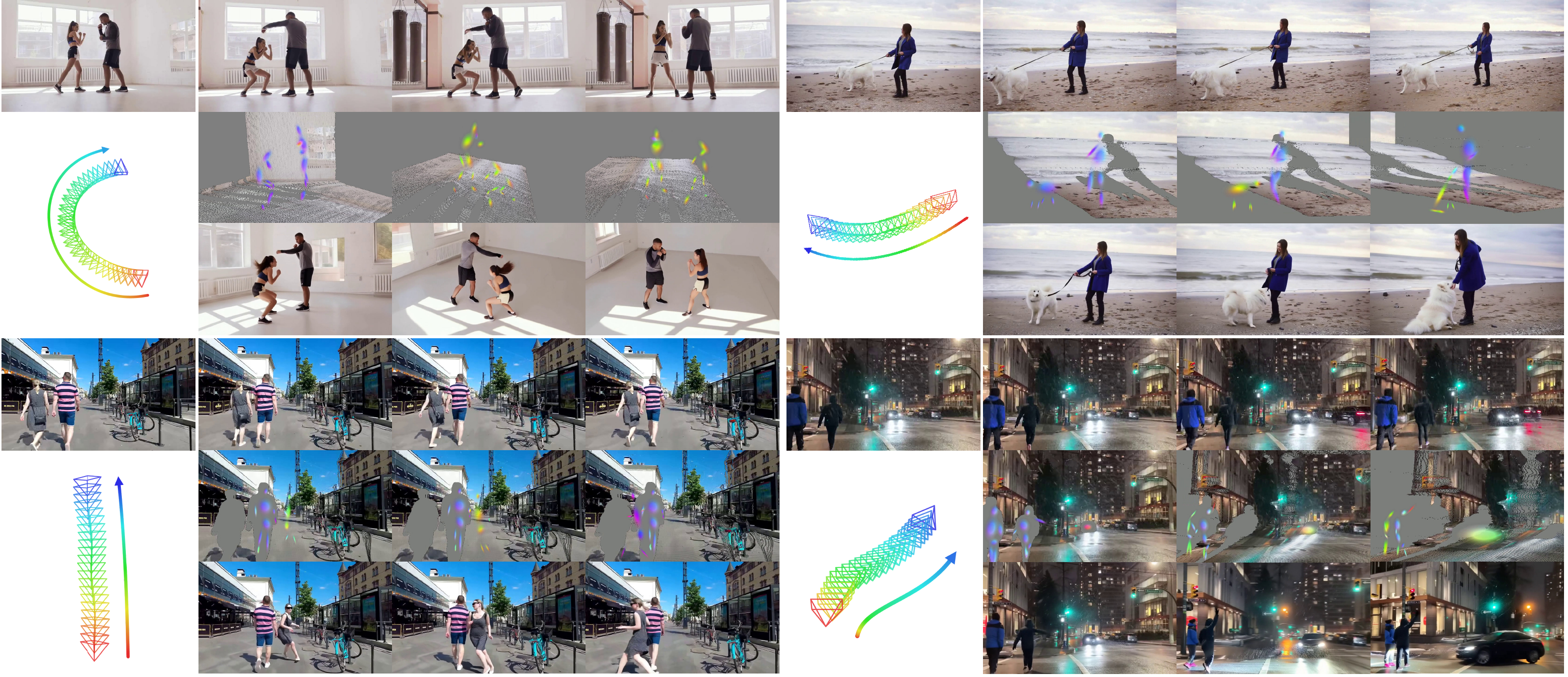}
  \caption{\textbf{Part-level 4D control.}
  Left: inputs; right: source frames (top), KPS controls (middle), and generated frames (bottom).
  Given an input image and a camera trajectory, KinePart animates every object part as the Kinematic Part State (KPS) prescribes, which enables large viewpoint changes, category-agnostic control, and fine-grained part-level motion editing.
  \emph{Top left}: the camera orbits the boxers.
  \emph{Top right}: edited the dog to turn around and run back to the woman petting it.
  \emph{Bottom left}: edited the woman to walk in a circle around the man.
  \emph{Bottom right}: edited the man to speed up then turn, the woman to wave, and the car to swerve toward her.}
  \label{fig:teaser}
\end{figure*}

\section{Introduction}
\label{sec:intro}

\begin{figure}[t]
  \centering
  \includegraphics[width=0.8\linewidth]{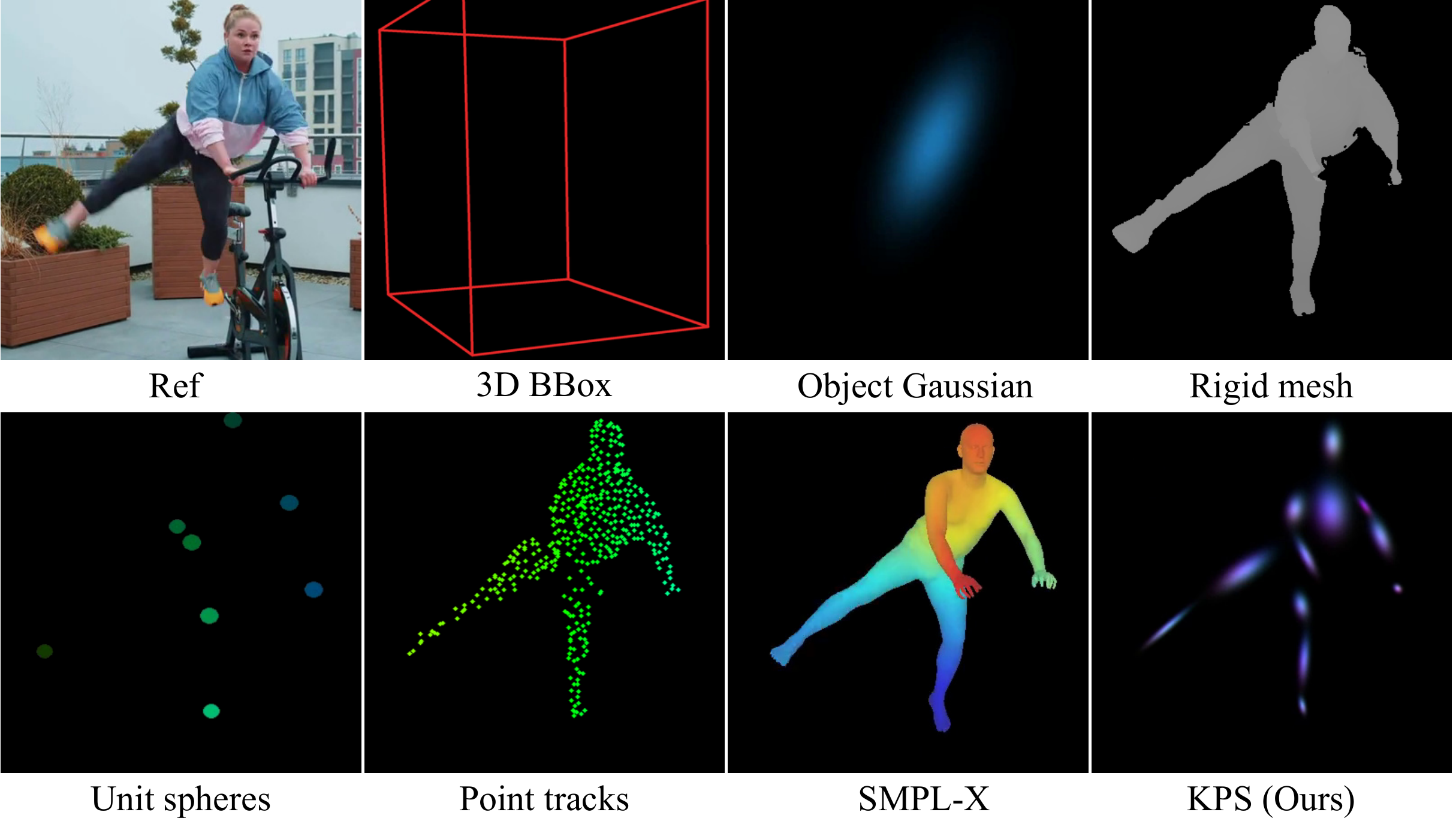}
  \caption{\textbf{Control representations.}
  3D bbox, object Gaussian, and rigid mesh move each object as a whole; unit spheres lack extent and orientation; point tracks require per-point editing; and SMPL-X covers only humans.
  Our KPS gives each kinematic part an oriented ellipsoid.}
  \label{fig:controls}
\end{figure}

Video world models aim to simulate how visual environments evolve over time, 
synthesizing future frames conditioned on agent actions or user-specified trajectories~\cite{zhu2025aether,chen2025deepverse,mao2025yume,zheng2026versecrafter,huang2025voyager,gu2026worldcraft}. 
While large-scale pretraining endows these models with strong visual priors, 
practical world simulation demands precise, 
disentangled 4D controllability---enabling users to independently direct camera ego-motion alongside the 3D translation, rotation, and articulation of dynamic objects (\cref{fig:teaser}). 
Early controllable video generators addressed either camera navigation in static scenes~\cite{wang2024motionctrl,he2024cameractrl,yu2024viewcrafter,ren2025gen3c} or 2D image-space object guidance via drag strokes~\cite{yin2023dragnuwa}, 
optical flow~\cite{shi2024motion}, and bounding boxes~\cite{wang2024boximator}. 
Because 2D projections inherently entangle object dynamics with camera motion and suffer from depth ambiguity~\cite{meng2026orthomotion,liu2026moright}, 
recent 3D-aware frameworks model both the camera and foreground entities within a shared world coordinate frame. 
However, these approaches abstract each object as a single monolithic 3D proxy---such as a 6-DoF pose~\cite{shuai2025free}, 3D bounding box~\cite{wang2025cinemaster}, 3D trajectory~\cite{zhang2026symphomotion}, single Gaussian~\cite{zheng2026versecrafter,wang2026kepler4d}, or rigid mesh~\cite{cao20264director} (\cref{fig:controls}). 
Treating dynamic subjects as rigid wholes restricts explicit control to global translation and rotation, 
leaving fine-grained articulated motion (e.g., swinging limbs) entirely to the diffusion prior~\cite{wang2026kepler4d,cao20264director}.

Extending 3D control from whole objects to articulated parts requires a representation that is simultaneously \emph{compact} for intuitive editing, \emph{category-agnostic} for open-world generalization, \emph{kinematically aligned} with rigidly moving sub-structures, \emph{geometrically expressive} of spatial extent and 3D orientation, and \emph{temporally coherent} across occlusions. 
Existing representations fall short on one or more of these fronts. 
Dense point tracks~\cite{geng2025motion,wang2025ati,chu2026wan,gu2025diffusion,namekata2026go} capture general non-rigid motion, but require cumbersome per-point manipulation and lack compact part-level handles. 
Skeletal poses and parametric body meshes~\cite{hu2024animate,zhu2024champ,cao2025uni3c,tan2026unimoca} offer structured articulation, yet remain restricted to predefined categories such as humans. 
Among category-free 3D primitives, Perception-as-Control~\cite{chen2025perception} relies on isotropic unit spheres that omit spatial extent and 3D orientation, whereas GenCine~\cite{zhang2026generative} applies rigid transformations to spatially sampled handles that need not align with true kinematic parts. 
Meanwhile, recent 4D part-analysis methods either predict part videos without accepting explicit trajectory controls~\cite{zhang2026stable} or recover dense rigid point groups rather than compact, continuous-time primitives~\cite{cheng2026mose3}, while part-level drag models~\cite{li2024dragapart,li2025puppet} rely on synthetic assets due to the scarcity of real-world 3D part annotations. 
Recovering a compact, category-agnostic, motion-coherent, and editable 4D part state directly from monocular real-world videos therefore remains an open challenge.

To bridge this gap, we introduce \textbf{KinePart}, a video world model for part-level 4D control that jointly steers camera trajectories and articulated part dynamics from a reference image (\cref{fig:teaser}). 
Our core insight is to approximate articulated objects as piecewise rigid in 3D, decomposing complex non-rigid motion into constituent parts governed by independent rigid transformations. 
We formalize this via the \textbf{Kinematic Part State (KPS)}, a compact world-frame representation pairing a static first-frame background point cloud with oriented part ellipsoids evolving along continuous-time $\mathrm{SE}(3)$ trajectories. 
Given a monocular video and object masks, we recover the KPS without category templates in two stages. 
First, we partition 3D point tracks by motion rigidity via spectral clustering and fit an oriented ellipsoid to each part using robust Kabsch alignment---naturally adapting the part count to the observed articulation and degenerating to a single ellipsoid when an object moves rigidly as a whole. 
Second, to suppress per-frame tracking jitter and interpolate through occlusions, we parameterize each part's continuous-time $\mathrm{SE}(3)$ trajectory using a dual polynomial--Fourier basis.

To synthesize controllable videos, we project the KPS into pixel-aligned RGB, depth, and mask control maps, which condition a frozen video diffusion backbone~\cite{wan2025wan} via a lightweight adapter while delegating unobserved geometry and background disocclusions to the generative prior. 
Crucially, we color-code each ellipsoid along its canonical principal axes; consequently, axial rotations (e.g., a twisting forearm) induce distinct chromatic variations in the rendered control maps, resolving the rotational ambiguity inherent to uniform primitives. 
Because the KPS models part kinematics explicitly in continuous time, it supports both reconstruction-driven animation and training-free part-level editing---allowing users to freeze specific parts at their canonical pose, amplify trajectory offsets, or retime motion without retraining. 
To facilitate scalable training and benchmarking, we build an automated monocular annotation pipeline and curate \textbf{KineParts-106K}, a dataset of 106.5K real-world clips annotated with dense captions and 4D part trajectories. 
On the KineParts-106K test set, KinePart achieves an FVD of 28.8 and reduces endpoint tracking error (EPE) by 65.4\% and 67.2\% relative to 4Director~\cite{cao20264director} and VerseCrafter~\cite{zheng2026versecrafter}, respectively, while preserving object identity and camera fidelity.

\section{Related Work}
\label{sec:related}

\paragraph{Camera Control.}
Controllable viewpoint synthesis generally follows either implicit pose conditioning or explicit geometric rendering. 
Implicit approaches inject camera extrinsics~\cite{wang2024motionctrl} or ray-based Pl\"ucker embeddings~\cite{he2024cameractrl,bahmani2025vd3d,bahmani2025ac3d,he2025cameractrl,li2025realcam} into video diffusion backbones, optionally enforcing epipolar constraints across frames~\cite{xu2024camco,zheng2024cami2v} or cross-video attention for synchronized multi-view generation~\cite{kuang2024collaborative,bai2025syncammaster}. 
Conversely, explicit geometry-guided methods render 3D structural priors along target trajectories, utilizing back-projected reference point clouds~\cite{yu2024viewcrafter,wang2026epic}, persistent 3D caches~\cite{ren2025gen3c,huang2025voyager}, hybrid point-SMPL representations~\cite{cao2025uni3c}, or dynamic point clouds reconstructed from driving videos~\cite{zhang2025recapture,yu2025trajectorycrafter}. 
Recent video world models further predict scene geometry with video frames~\cite{chen2025deepverse,zhu2025aether} or steer long-horizon rollouts via discrete action inputs~\cite{mao2025yume}. 
However, these methods focus primarily on navigating static environments or re-rendering observed scenes; KinePart instead augments static background point clouds with category-agnostic, articulated part ellipsoids to jointly direct camera ego-motion and fine-grained foreground dynamics.

\paragraph{Object Motion Control.}
Existing object motion controllers vary in spatial and structural granularity. 
In image space, motion is commonly guided via sparse trajectories~\cite{yin2023dragnuwa,zhang2025tora,wu2024draganything}, optical flow~\cite{shi2024motion,niu2024mofa,burgert2025go}, or bounding boxes and masks~\cite{wang2024boximator,zhou2025trackgo,li2025magicmotion}, alongside training-free test-time optimization of attention or noise latents~\cite{jain2024peekaboo,ma2024trailblazer,qiu2024freetraj,yang2024direct}. 
To alleviate 2D depth ambiguity, recent works lift control signals to depth-augmented trajectories~\cite{wang2025levitor,wang2026objctrl} or 6-DoF entity poses~\cite{fu20253dtrajmaster}, yet still manipulate each object as a rigid unit. 
At a finer granularity, dense points~\cite{geng2025motion,wang2025ati,chu2026wan,zhang2025motionpro} capture non-rigid deformation but lack compact part-level handles for editing, whereas skeletal poses~\cite{hu2024animate,zhang2024mimicmotion} and parametric body meshes~\cite{zhu2024champ,cao2025uni3c} remain restricted to human-centric domains. 
Meanwhile, category-free part-level approaches rely on 2D region transfer~\cite{siarohin2021motion}, synthetic 3D drag datasets~\cite{li2024dragapart,li2025puppet}, or joint video-part prediction without accepting explicit 3D trajectory inputs~\cite{zhang2026stable}. 
In contrast, we recover category-agnostic, oriented 3D ellipsoids with independent $\mathrm{SE}(3)$ motions directly from monocular real-world videos for explicit part-level control.

\paragraph{Joint Camera and Object Control.}
Early joint control frameworks pair camera trajectories with 2D motion cues---including 2D trajectories~\cite{wang2024motionctrl,zheng2026vidcraft3,meng2026orthomotion,liu2026moright}, bounding boxes~\cite{yang2024direct,yin2026holo,wang2026worlddirector}, and point tracks~\cite{li2025image,feng2025i2vcontrol,shin2026motionstream,xing2025motioncanvas,namekata2026go}---which inherently entangle object articulation with viewpoint projection. 
To decouple ego-motion from foreground dynamics, 3D-aware frameworks model both within a shared world coordinate frame via 3D bounding boxes~\cite{wang2025cinemaster,kizil2026lamp}, 3D trajectories~\cite{zhang2026symphomotion,gu2026worldcraft,vu2026track,li20264dstreamctrl}, holistic 3D Gaussians or meshes~\cite{zheng2026versecrafter,wang2026kepler4d,cao20264director,zhang2025i2v3d}, and dense point clouds~\cite{hu2026preserve,gu2025diffusion}. 
Nevertheless, these formulations either abstract dynamic subjects into monolithic rigid proxies, require cumbersome per-point editing, or rely on isotropic spheres and spatially sampled handles~\cite{chen2025perception,zhang2026generative} that omit kinematic alignment, spatial extent, or 3D orientation. 
KinePart bridges this gap by decomposing in-the-wild objects into motion-rigid parts and parameterizing each as an axis-color-coded oriented ellipsoid along a continuous-time $\mathrm{SE}(3)$ trajectory, enabling compact, disentangled, and editable 4D control.
\section{Method}
\label{sec:method}

\begin{figure*}[t]
  \centering
  \includegraphics[width=\linewidth]{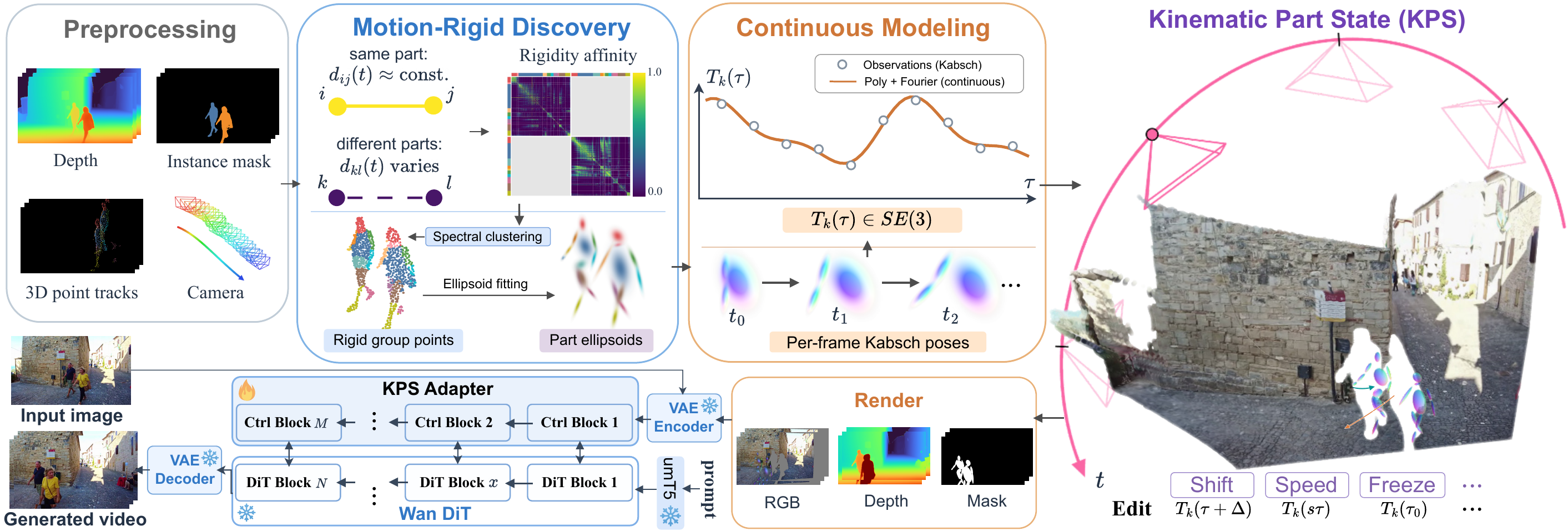}
  \caption{\textbf{Overview.}
  Top: from a monocular video, we estimate depth, instance masks, 3D point tracks and camera poses, split each object into rigid parts by spectral clustering of the rigidity affinity between tracks, and fit each part with an oriented ellipsoid.
  Starting from per-frame Kabsch poses, we fit a continuous-time trajectory $\mathbf T_k(\tau)\in\mathrm{SE}(3)$ to each part with polynomial and Fourier bases.
  The ellipsoids, their trajectories and the first-frame background point cloud form the KPS, which can be edited by shifting $\mathbf T_k$ in time, changing its speed, freezing it, etc.
  Bottom: the KPS is rendered into RGB, depth and mask control maps, which the trainable KPS adapter injects into the frozen Wan DiT to generate the video from the input image and the prompt.}
  \label{fig:overview}
\end{figure*}

\cref{fig:overview} overviews KinePart. 
In this section, we first formulate part-level 4D video generation via the Kinematic Part State, which pairs a static background point cloud with oriented part ellipsoids in a shared world frame (\cref{sec:problem}). 
From a monocular video, we recover the KPS without category templates by clustering 3D point tracks via motion rigidity to initialize canonical part ellipsoids (\cref{sec:init}) and fitting a continuous-time $\mathrm{SE}(3)$ trajectory to each part (\cref{sec:motion}). 
The KPS is then rendered into axis-color-coded control maps to condition a frozen video diffusion backbone through a lightweight adapter (\cref{sec:gen}).

\subsection{Problem Formulation}
\label{sec:problem}
Given a reference image $I$, text prompt $c$, camera intrinsics $\{\mathbf K^t\}$, world-to-camera extrinsics $\{\mathbf E^t\}$, global depth scale $s_z$, target resolution $H\times W$, and KPS $\mathcal S$, 
we formulate controllable video generation as
\begin{equation}
V=G_\theta\big(I,c,\mathcal R(\mathcal S,\{\mathbf E^t,\mathbf K^t\};s_z,H,W)\big),
\label{eq:task}
\end{equation}
where $\mathcal R$ projects $\mathcal S$ into pixel-aligned control maps for the generative backbone $G_\theta$. 
Defined within a shared world coordinate frame, $\mathcal S$ comprises a static background point cloud $\mathcal P$ and $K$ dynamic part primitives aggregated across foreground objects ($K=\sum_o K_o$, where $K_o=1$ degenerates to object-level rigid control):
\begin{equation}
\mathcal S=\big(\mathcal P,\{(\bar{\boldsymbol\mu}_k,\bar{\boldsymbol\Sigma}_k,\mathbf T_k)\}_{k=1}^{K}\big),\; K=\sum_oK_o.
\label{eq:state}
\end{equation}
Fitted to observed surface tracks (with empty clusters discarded), each part $k$ is parameterized by a canonical centroid $\bar{\boldsymbol\mu}_k\in\mathbb R^3$, a spatial covariance $\bar{\boldsymbol\Sigma}_k=\mathbf U_k\operatorname{diag}(\boldsymbol\lambda_k)\mathbf U_k^\top$ (regularized as $\bar{\boldsymbol\Sigma}_k+\epsilon\mathbf I$ when rank-deficient) defining ellipsoid semi-axes $\rho_k\sqrt{\lambda_{ki}}$ with a per-part scale $\rho_k>0$, and a continuous-time rigid trajectory $\mathbf T_k:[0,1]\rightarrow\mathrm{SE}(3)$.
Anchoring the canonical state at $\mathbf T_k(0)=(\mathbf I,\mathbf 0)$ with initial coordinates $\mathbf Y_i=\mathbf X_i^0$, the transformation $\mathbf T_k(t)=(\mathbf R_k(t),\mathbf t_k(t))$ maps member tracks to $\hat{\mathbf X}_i^t=\mathbf R_k(t)(\mathbf Y_i-\bar{\boldsymbol\mu}_k)+\boldsymbol\mu_k(t)$ and propagates the part ellipsoid according to
\begin{equation}
\begin{aligned}
\boldsymbol\mu_k(t)&=\bar{\boldsymbol\mu}_k+\mathbf t_k(t),\\
\boldsymbol\Sigma_k(t)&=\mathbf R_k(t)\bar{\boldsymbol\Sigma}_k\mathbf R_k(t)^\top .
\end{aligned}
\label{eq:motion}
\end{equation}
Rather than enforcing predefined semantic partitions or physical joint, contact, and collision constraints, $\mathcal S$ captures observed piecewise-rigid kinematics. 
In video reconstruction, $\mathcal S$ is recovered from the source video under identical observations across compared methods; in single-image authoring and editing, $\mathcal S$ is directly supplied or manipulated from the canonical state.

\subsection{Part Initialization}
\label{sec:init}

\paragraph{3D Point Tracking.}
We estimate metric-scaled world-to-camera poses $\{\mathbf E^t\}$ and dense metric depth maps using MegaSaM~\cite{li2025megasam}, 
defining the world coordinate frame by the first frame's camera.
Dynamic foreground regions are segmented via Grounded-SAM2~\cite{liu2024grounding,ravi2025sam}, while static background pixels outside the union of object masks over time establish the background point cloud $\mathcal{P}$.
To handle camera ego-motion, background tracks are stabilized through camera pose compensation.
For each segmented object, we leverage TAPIP3D~\cite{zhang2026tapip3d} to extract up to $2,500$ persistent 3D point tracks.
To maintain track density under heavy occlusion and large deformations, we perform temporal re-seeding every $20$ frames.
Newly seeded tracks are mapped to their corresponding part clusters by anchoring them to the local coordinate system via robust Kabsch alignment over their initial visibility window.
Tracks visible for fewer than two frames are filtered out to suppress spurious noise.
Finally, observation uncertainties $\sigma_i(t)$ are modeled as a linear function of depth, regressed empirically from the residual errors of camera-compensated background tracks.

\paragraph{Motion-Rigid Part Discovery.}
We define a kinematic part as a spatially coherent cluster sharing an approximately uniform rigid transformation. 
Because distance invariance $d_{ij}(t)=\Vert\mathbf{X}_i^t-\mathbf{X}_j^t\Vert$ is susceptible to non-rigid deformations, 
we construct affinity matrices from median-centered pairwise distances normalized by background-calibrated depth uncertainties $\sigma_i(t)$.

As detailed in \cref{alg:parts}, 
we compute robust spatial affinities, project the affinity matrix onto the positive semidefinite cone, and use its leading eigenvalues and eigenvectors to estimate the optimal part count $K_o$ and soft cluster assignments. 
We refine these boundaries using robust Kabsch alignments weighted by visibility and tracking uncertainty. 
Parts failing to maintain a minimum number of non-collinear tracks are merged into adjacent regions. 
The canonical points $\mathbf{Y}_i$ yield the part centroid $\bar{\boldsymbol\mu}_k$ and spatial covariance $\bar{\boldsymbol\Sigma}_k$. 
We scale the covariance by the 90th Mahalanobis distance percentile to bound the ellipsoid to the observed surface shell, 
falling back to camera-frame axes when eigenvalue gaps fall below threshold $\gamma$.

\begin{algorithm}[t]
  \caption{Motion-rigid part discovery}
  \label{alg:parts}
  \small
  \begin{algorithmic}[1]
    \Require Object tracks, static background tracks
    \Ensure $K_o$ and $\mathbf G$
    \State Fit $\sigma_i(t)=c_0+c_1z_i(t)\ge\epsilon_\sigma$, $c_0,c_1\ge0$, by robustly regressing $e_b^t=\|\mathbf X_b^t-\operatorname{median}_u\mathbf X_b^u\|_2$ on $z_b^t$
    \State Select $N=512$ by first-frame 3D farthest-point sampling
    \For{each pair $(i,j)$}
      \State $\bar d_{ij}\gets\operatorname{median}_t d_{ij}(t)$ when co-visible
      \State $r_{ij}\gets\operatorname{q}_{90}(|d_{ij}(t)-\bar d_{ij}|/\sqrt{\sigma_i(t)^2+\sigma_j(t)^2})$
      \State $\mathbf Z_{ij}\gets\exp(-r_{ij}^2/2)$; zero for non-$k_s$-neighbors or co-visibility $<\tau_v$
    \EndFor
    \State $\mathbf Z\gets\arg\min_{\mathbf H\succeq0,\,H_{ii}=1}\|\mathbf H-(\mathbf Z+\mathbf Z^\top)/2\|_F$
    \State $K_o\gets\#\{\lambda_m>\alpha\sum_{l=1}^{N}\lambda_l\}$ from $\mathbf Z$
    \State $\mathbf U\gets$ leading $K_o$ eigenvectors scaled by $\sqrt{\lambda_m}$; normalize rows
    \State Run $K_o$-means on $\mathbf U$; set $\mathbf A$ to distance-based soft responsibilities and $\mathbf G$ to their one-hot argmax
    \State Assign remaining tracks by sampled affinity; fit all members
  \end{algorithmic}
\end{algorithm}

\subsection{Continuous Part-Trajectory Modeling}
\label{sec:motion}
\paragraph{Continuous-Time Formulation.}
While per-frame Kabsch estimates provide initial alignments, they operate independently per frame and suffer from temporal jitter and occlusion artifacts~\cite{zeng2022smoothnet}.
To enforce temporal coherence, we model each part trajectory $\mathbf{T}_k(t)$ as a continuous-time function optimized jointly across all frames~\cite{furgale2015continuous}.
This global formulation regularizes noisy observations, interpolates through occlusions, and supports arbitrary temporal re-sampling.
To balance smooth low-frequency motion with high-frequency articulation,
we adopt a dual-domain representation combining polynomial and Fourier bases.
The trajectory offset relative to the canonical pose over normalized time $\tau \in [0, 1]$ is formulated as:
\begin{equation}
\Delta(\tau) = \sum_{d=1}^{D}\left(\mathbf{a}_d \tau^d + \mathbf{b}_d \sin(2\pi d\tau) + \mathbf{c}_d \big(\cos(2\pi d\tau)-1\big)\right),
\label{eq:basis}
\end{equation}
where $\{\mathbf{a}_d, \mathbf{b}_d, \mathbf{c}_d\}$ are learnable coefficients and $D$ represents the basis order.
Applying offset components $\mathbf{t}_k(t)=\Delta^\mu_k(\tau)$ and $\Delta^q_k(\tau)$ to the canonical center $\bar{\boldsymbol\mu}_k$ and identity quaternion $\mathbf{q}_0$ yields the continuous trajectory $\boldsymbol{\mu}_k(t)$ and normalized orientation quaternion $\mathbf{q}_k(t)=\frac{\mathbf{q}_0+\Delta^q_k(\tau)}{\|\mathbf{q}_0+\Delta^q_k(\tau)\|_2}$.

\paragraph{Trajectory Optimization.}
Trajectory parameters are optimized by minimizing the uncertainty-weighted 3D error against observed tracks:
\begin{equation}
\mathcal{L}_k = \sum_{t}\sum_{i\in\Omega_k^t}\left\|\mathbf{W}_i^t\left(\hat{\mathbf{X}}_i^t - \mathbf{X}_i^t\right)\right\|_1,
\label{eq:loss}
\end{equation}
where $\Omega_k^t$ denotes active member tracks for part $k$ at frame $t$, and $\mathbf{W}_i^t$ weights residuals inversely to estimated tracking uncertainty.

\subsection{Conditioning and Generation Pipeline}
\label{sec:gen}
To guide the video diffusion model with explicit 3D geometry, 
the rendered KPS $\mathcal{S}$ is projected into pixel-aligned RGB, depth, and foreground mask control sequences.
To resolve rotational ambiguities inherent to symmetric primitives (e.g., axial rotation along a limb), 
we introduce a canonical coordinate coloring scheme. 
Each oriented part ellipsoid is color-coded according to its normalized canonical surface coordinates along principal axes aligned with the initial camera frame. 
Consequently, any rotational articulation introduces distinct, observable chromatic shifts in the rendered control maps.

Our generator $G_\theta$ builds upon the pretrained Wan2.1-T2V-14B architecture with frozen backbone weights to preserve large-scale generative priors. 
Rendered RGB and depth controls are encoded via the native VAE and injected into the diffusion blocks through a lightweight trainable KPS adapter, 
while unobserved geometry and background disocclusions are handled by the generative prior. 
At inference, KPS representations extracted from reference videos can be directly manipulated (e.g., scaled, phase-shifted, or frozen) to drive novel, zero-shot articulated animations without retraining.
\section{Dataset}
\label{sec:data}

\begin{figure}[t]
  \centering
  \includegraphics[width=0.99\linewidth]{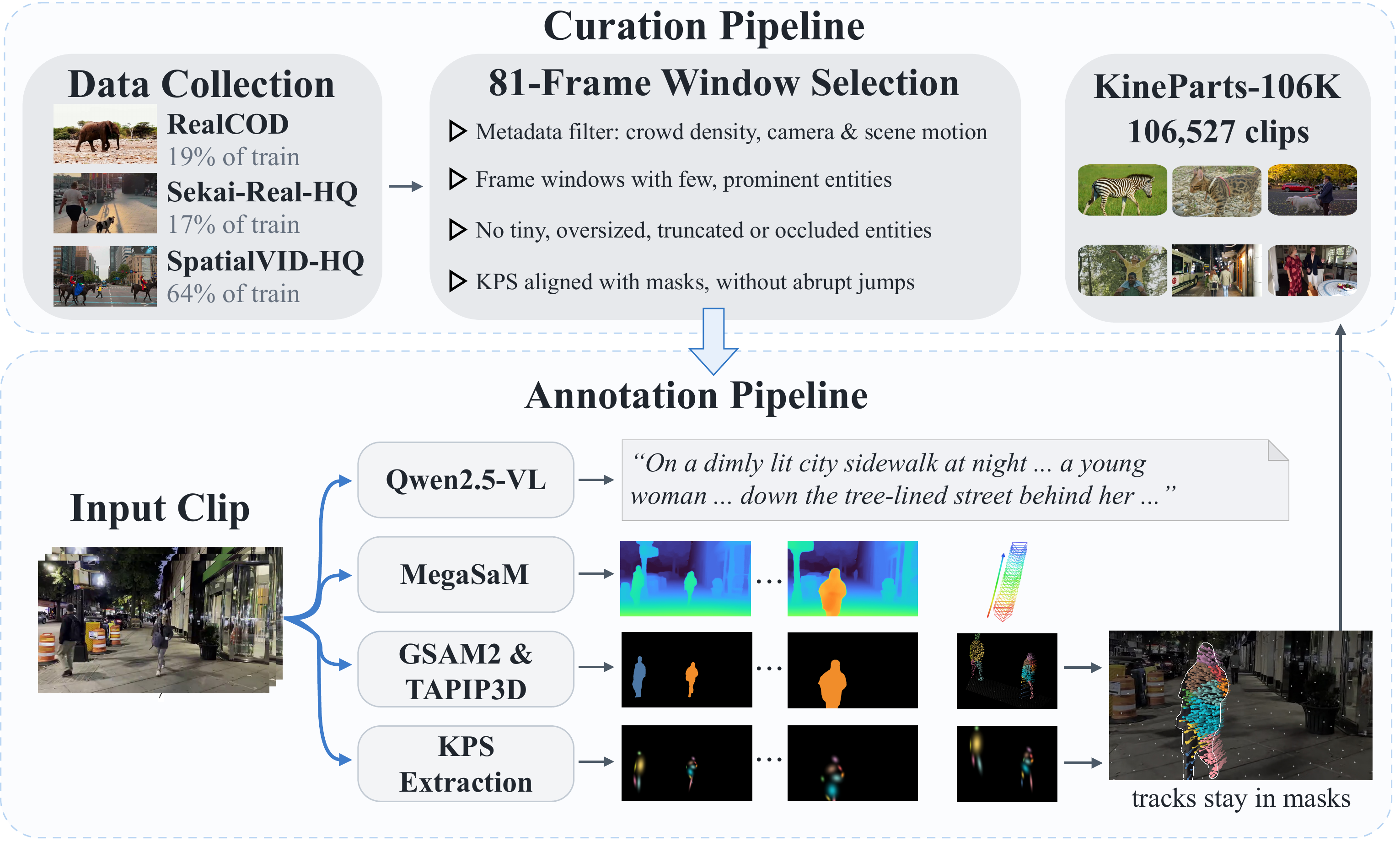}
  \caption{\textbf{Dataset pipeline.}
  The curation pipeline (top) selects 81-frame windows with a few prominent entities from three sources.
  In the annotation pipeline (bottom), each window is captioned by Qwen2.5-VL, while its KPS is recovered from MegaSaM geometry, Grounded-SAM2 masks and TAPIP3D tracks.
  Only windows whose tracks stay in the masks enter KineParts-106K.}
  \label{fig:dataset}
\end{figure}

To support scalable training and rigorous evaluation of part-level 4D video generation, we curate \textbf{KineParts-106K}, 
a large-scale real-world video dataset pairing complex monocular footage with dense textual captions and structured KPSs (\cref{fig:dataset}).

\paragraph{Source Video Collection.}
Our raw corpus aggregates three established benchmarks: 
RealCOD~\cite{zhang2026symphomotion}, 
featuring dynamic subjects captured under complex camera trajectories; 
Sekai-Real-HQ~\cite{li2026sekai}, 
providing first-person urban navigation footage; 
and SpatialVID-HQ~\cite{wang2026spatialvid}, 
offering diverse in-the-wild scenes with unconstrained ego-motion.

\paragraph{Annotation Pipeline.}
All video clips are standardized to 81 frames to match the temporal window of our diffusion backbone. 
For RealCOD, temporal windows are retained when Grounded-SAM2 segmentations reliably track moving subjects. 
For Sekai-Real-HQ and SpatialVID-HQ, non-overlapping windows containing prominent foreground entities are extracted, while excessively truncated or occluded instances are filtered out.
Each selected clip is processed via Qwen2.5-VL-72B~\cite{bai2025qwen25vltechnicalreport} to generate descriptive text prompts following the Cosmos-3 protocol~\cite{agarwal2026cosmos}. 
Using native camera intrinsics along with depth and extrinsics recovered via MegaSaM~\cite{li2025megasam}, 
we execute our automated KPS extraction pipeline. 
Specifically, TAPIP3D tracks are clustered via motion rigidity for part association, 
followed by global continuous-time trajectory optimization. 
Clips exhibiting severe tracking failure, occlusion anomalies, or mask-track drift are pruned to ensure annotation fidelity.

\paragraph{Dataset Statistics and Splits.}
KineParts-106K comprises 106,527 curated clips partitioned into 105,927 training instances and 600 test instances. The training set draws approximately 19\% from RealCOD, 17\% from Sekai-Real-HQ, and 64\% from SpatialVID-HQ. 
The test set is evenly split across the three source domains, with half sampled for high-amplitude articulation to rigorously benchmark part-level control precision.
\section{Experiments}
\label{sec:exp}

\subsection{Experimental Setup}
\label{sec:setup}

\begin{table}[!t]
  \caption{\textbf{Video quality.}
  We report VBench-I2V scores and visual quality metrics (FID, FVD).
  Imag.\ Qual., Aes.\ Qual., Dyn.\ Deg., Mot.\ Smooth., Bg.\ Cons.\ and Subj.\ Cons.\ denote imaging quality, aesthetic quality, dynamic degree, motion smoothness, background consistency and subject consistency.
  The best results are in \textbf{bold}.}
  \label{tab:quality}
  \centering
  \small
  \setlength{\tabcolsep}{4pt}
  \resizebox{\linewidth}{!}{%
  \begin{tabular}{lcccccccccccc}
    \toprule
    \textbf{Method}
    & \begin{tabular}[c]{@{}c@{}}\textbf{Base}\\\textbf{model}\end{tabular}
    & \begin{tabular}[c]{@{}c@{}}\textbf{Overall}\\\textbf{Score}$\uparrow$\end{tabular}
    & \begin{tabular}[c]{@{}c@{}}\textbf{Imag.}\\\textbf{Qual.}$\uparrow$\end{tabular}
    & \begin{tabular}[c]{@{}c@{}}\textbf{Aes.}\\\textbf{Qual.}$\uparrow$\end{tabular}
    & \begin{tabular}[c]{@{}c@{}}\textbf{Dyn.}\\\textbf{Deg.}$\uparrow$\end{tabular}
    & \begin{tabular}[c]{@{}c@{}}\textbf{Mot.}\\\textbf{Smooth.}$\uparrow$\end{tabular}
    & \begin{tabular}[c]{@{}c@{}}\textbf{Bg.}\\\textbf{Cons.}$\uparrow$\end{tabular}
    & \begin{tabular}[c]{@{}c@{}}\textbf{Subj.}\\\textbf{Cons.}$\uparrow$\end{tabular}
    & \begin{tabular}[c]{@{}c@{}}\textbf{I2V}\\\textbf{Bg.}$\uparrow$\end{tabular}
    & \begin{tabular}[c]{@{}c@{}}\textbf{I2V}\\\textbf{Subj.}$\uparrow$\end{tabular}
    & \textbf{FID}$\downarrow$ & \textbf{FVD}$\downarrow$ \\
    \midrule
    \textbf{PaC}~\cite{chen2025perception} & SD1.5 & 82.35 & 67.36 & 49.48 & 70.67 & 98.02 & 89.42 & 90.76 & 96.01 & 97.07 & 18.39 & 132.3 \\
    \textbf{VerseCrafter}~\cite{zheng2026versecrafter} & Wan2.1 & 85.97 & 71.94 & 52.74 & 84.33 & 99.01 & 92.39 & 92.96 & 96.54 & 97.88 & 9.91 & 52.7 \\
    \textbf{SymphoMotion}~\cite{zhang2026symphomotion} & Wan2.1 & 85.80 & 70.95 & 52.36 & 86.00 & 98.91 & 91.55 & 92.69 & 96.31 & 97.63 & 8.37 & 49.4 \\
    \textbf{GWTT}~\cite{namekata2026go} & Wan2.2 & 85.50 & 71.91 & 49.99 & 84.33 & 98.93 & 92.49 & 92.97 & 95.87 & 97.54 & 7.87 & 41.5 \\
    \textbf{4Director}~\cite{cao20264director} & Wan2.1 & 85.63 & 71.97 & 52.75 & 86.00 & 98.68 & 91.87 & 92.18 & 95.29 & 96.29 & 11.75 & 79.6 \\
    \textbf{GenCine}~\cite{zhang2026generative} & Wan2.1 & 85.05 & 70.58 & 51.40 & 85.33 & 98.64 & 91.90 & 91.00 & 95.14 & 96.44 & 13.13 & 93.6 \\
    \midrule
    \rowcolor{OursBlue}
    \textbf{Ours} & Wan2.1 & \textbf{86.53} & \textbf{72.10} & \textbf{52.93} & \textbf{87.00} & \textbf{99.03} & \textbf{93.30} & \textbf{93.04} & \textbf{96.75} & \textbf{98.08} & \textbf{7.46} & \textbf{28.8} \\
    \bottomrule
  \end{tabular}}
\end{table}

\begin{table}[!t]
  \caption{\textbf{Motion control accuracy.}
  We report camera control metrics (RotErr, TransErr) and object motion metrics (ObjMC, EPE~\cite{geng2025motion}, PA-EPE~\cite{kanazawa2018end}, IG-IoU~\cite{cao20264director}) on the generated videos.}
  \label{tab:control}
  \centering
  \small
  \setlength{\tabcolsep}{8pt}
  \begin{tabular}{lcccccc}
    \toprule
    \textbf{Method} & \textbf{RotErr}$\downarrow$ & \textbf{TransErr}$\downarrow$ & \textbf{ObjMC}$\downarrow$
    & \textbf{EPE}$\downarrow$ & \textbf{PA-EPE}$\downarrow$ & \textbf{IG-IoU}$\uparrow$ \\
    \midrule
    \textbf{PaC}~\cite{chen2025perception} & 4.291 & 9.614 & 0.613 & 29.99 & 0.023 & 40.53 \\
    \textbf{VerseCrafter}~\cite{zheng2026versecrafter} & 4.827 & 6.383 & 0.525 & 36.71 & 0.021 & 64.61 \\
    \textbf{SymphoMotion}~\cite{zhang2026symphomotion} & 2.123 & 6.924 & 0.597 & 41.19 & 0.022 & 60.71 \\
    \textbf{GWTT}~\cite{namekata2026go} & 1.850 & 3.239 & 0.791 & 13.75 & \textbf{0.015} & 80.12 \\
    \textbf{4Director}~\cite{cao20264director} & 2.454 & 6.461 & 0.989 & 34.80 & 0.024 & 58.20 \\
    \textbf{GenCine}~\cite{zhang2026generative} & 5.063 & 8.432 & 0.514 & 35.53 & 0.021 & 58.76 \\
    \midrule
    \rowcolor{OursBlue}
    \textbf{Ours} & \textbf{1.677} & \textbf{2.949} & \textbf{0.322} & \textbf{12.03} & 0.016 & \textbf{80.79} \\
    \bottomrule
  \end{tabular}
\end{table}

\paragraph{Implementation details.}
We build the KPS adapter upon the Wan2.1-T2V-14B model~\cite{wan2025wan}.
The backbone is kept frozen and only the adapter is trained; the training details are given in the supplementary material.
Inference uses 30 sampling steps and a guidance scale of 5.0, accelerated by TeaCache~\cite{liu2025timestep}.
Generating an 81-frame clip takes about 317 seconds on a single H200 GPU, with a peak memory of about 91 GB; we analyze the inference cost in the supplementary material.
The motion coefficients $\mathbf{a}_d$, $\mathbf{b}_d$ and $\mathbf{c}_d$ in \cref{eq:basis} are initialized from the per-frame Kabsch poses and optimized with Adam~\cite{kingma2014adam}.

\begin{figure}[!t]
  \centering
  \includegraphics[width=\linewidth]{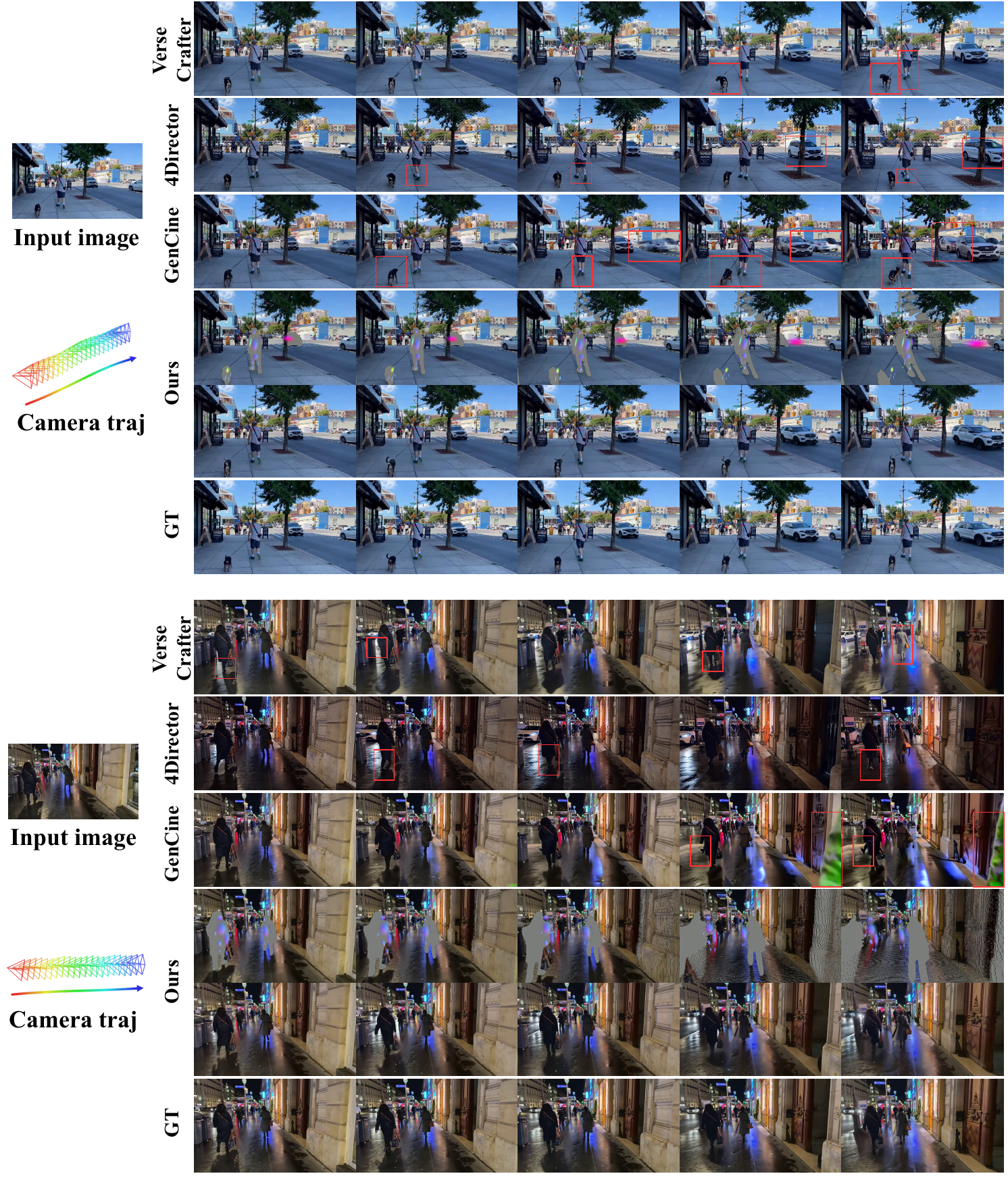}
  \caption{\textbf{Joint camera and object control.}
  While keeping the camera motion accurate, our method makes every object part follow its target motion, including the swinging limbs.}
  \label{fig:quali}
\end{figure}

\paragraph{Evaluation metrics.}
We measure visual quality (VBench-I2V~\cite{huang2024vbench,huang2025vbench++}, FID~\cite{heusel2017gans}, FVD~\cite{unterthiner2018towards}), camera control (RotErr, TransErr~\cite{he2024cameractrl}), object control (ObjMC~\cite{wang2024motionctrl}, EPE~\cite{geng2025motion,namekata2026go}, PA-EPE~\cite{kanazawa2018end}, IG-IoU~\cite{cao20264director}) and control-signal accuracy.
Point metrics are computed on 20\% of each object's tracks, which are held out from every method's control and re-tracked with CoTracker3~\cite{karaev2025cotracker3} rather than our training tracker; the full protocol and metric definitions are given in the supplementary material.

\subsection{Comparison with Existing Methods}
\label{sec:compare}

\begin{figure}[!t]
  \centering
  \includegraphics[width=\linewidth]{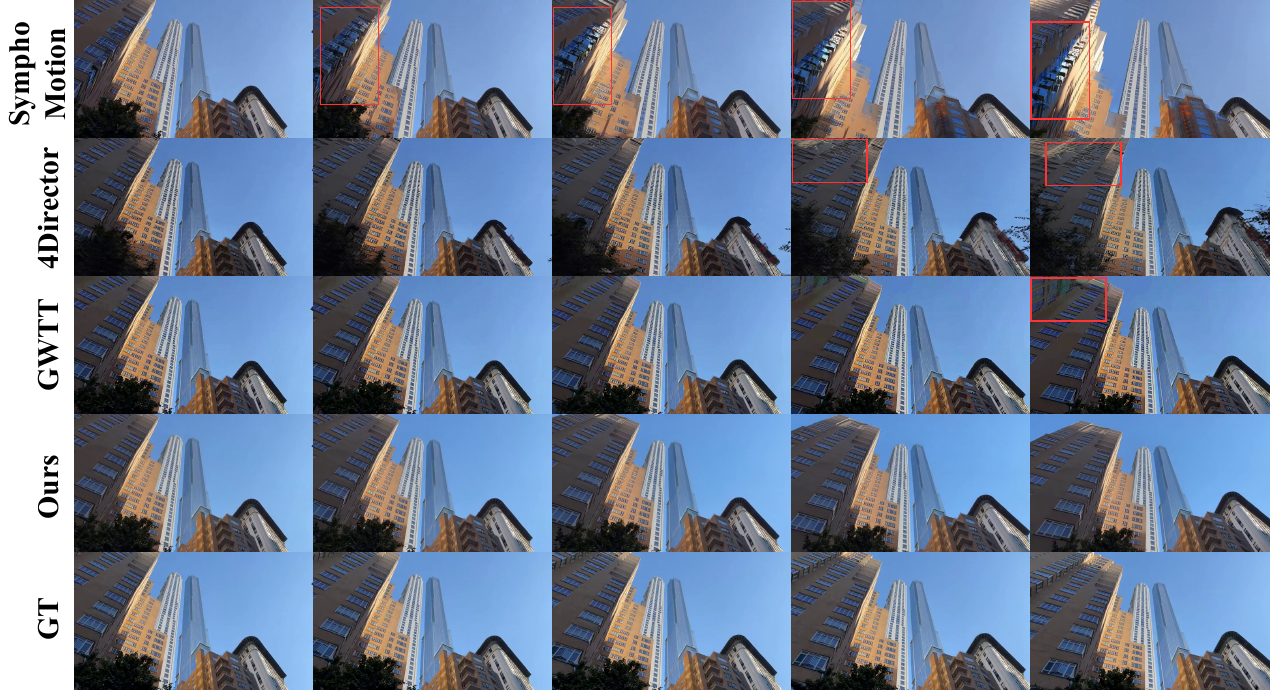}
  \caption{\textbf{Independent camera control.}
  Our method preserves the plausible structure of the buildings, such as straight facades and regular windows.}
  \label{fig:camera}
\end{figure}

\begin{table}[!t]
  \caption{\textbf{Camera-only control.}
  We report the VBench-I2V Overall Score and camera control metrics on static scenes.}
  \label{tab:camera}
  \centering
  \small
  \setlength{\tabcolsep}{10pt}
  \begin{tabular}{lccc}
    \toprule
    \textbf{Method} & \textbf{Overall Score}$\uparrow$ & \textbf{RotErr}$\downarrow$ & \textbf{TransErr}$\downarrow$ \\
    \midrule
    \textbf{PaC}~\cite{chen2025perception} & 79.38 & 2.538 & 5.431 \\
    \textbf{Uni3C}~\cite{cao2025uni3c} & 84.04 & 1.375 & 4.746 \\
    \textbf{VerseCrafter}~\cite{zheng2026versecrafter} & 82.65 & 1.878 & 4.678 \\
    \textbf{SymphoMotion}~\cite{zhang2026symphomotion} & 84.06 & 1.747 & 7.469 \\
    \textbf{GWTT}~\cite{namekata2026go} & 82.68 & 0.797 & 2.018 \\
    \textbf{4Director}~\cite{cao20264director} & 84.07 & 1.291 & 7.921 \\
    \textbf{GenCine}~\cite{zhang2026generative} & 84.02 & 3.844 & 9.227 \\
    \midrule
    \rowcolor{OursBlue}
    \textbf{Ours} & \textbf{84.12} & \textbf{0.741} & \textbf{2.016} \\
    \bottomrule
  \end{tabular}
\end{table}

\begin{table}[!t]
  \caption{\textbf{Accuracy of the control signals.}
  We report point tracking metrics in the image plane (2D EPE~\cite{geng2025motion}, $<\!\delta^{x}_{\mathrm{avg}}$~\cite{doersch2022tap}) and in 3D camera coordinates (3D EPE~\cite{wang2025shape}, APD$_{\mathrm{3D}}$~\cite{koppula2024tapvid}), computed on the control signals before any video is generated.}
  \label{tab:signal}
  \centering
  \small
  \setlength{\tabcolsep}{10pt}
  \begin{tabular}{lcccc}
    \toprule
    \textbf{Method} & \textbf{2D EPE}$\downarrow$ & $\boldsymbol{<\!\delta^{x}_{\mathrm{avg}}}\uparrow$
    & \textbf{3D EPE}$\downarrow$ & \textbf{APD}$_{\mathbf{3D}}\uparrow$ \\
    \midrule
    \textbf{PaC}~\cite{chen2025perception} & 13.23 & 65.68 & 0.019 & 36.23 \\
    \textbf{VerseCrafter}~\cite{zheng2026versecrafter} & 32.62 & 37.39 & 0.047 & 15.04 \\
    \textbf{SymphoMotion}~\cite{zhang2026symphomotion} & 34.81 & 36.28 & -- & -- \\
    \textbf{4Director}~\cite{cao20264director} & 13.60 & 62.69 & 0.018 & 36.33 \\
    \midrule
    \rowcolor{OursBlue}
    \textbf{Ours} & \textbf{6.33} & \textbf{76.87} & \textbf{0.011} & \textbf{46.07} \\
    \bottomrule
  \end{tabular}
\end{table}

\begin{figure}[!t]
  \centering
  \includegraphics[width=\linewidth]{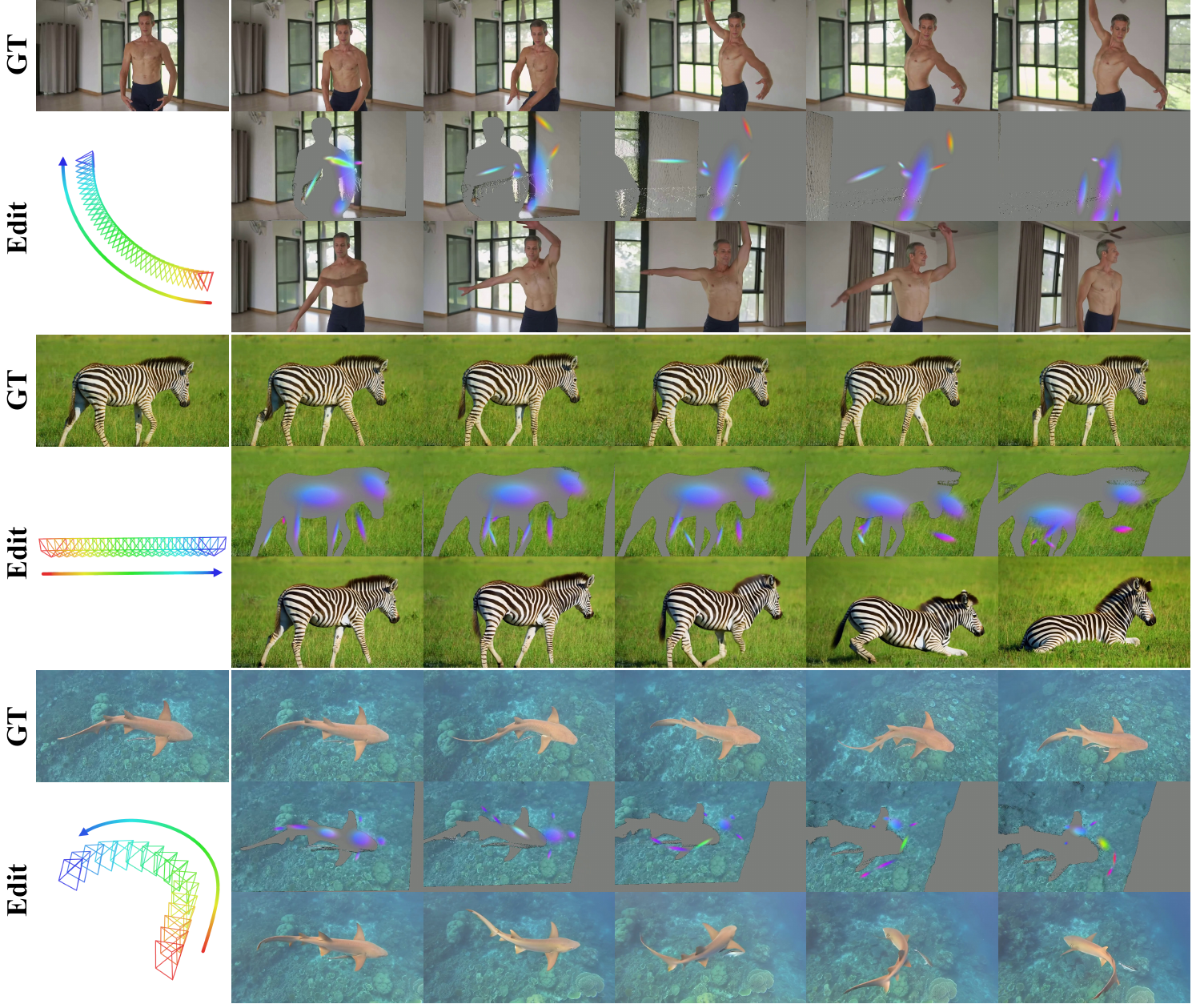}
  \caption{\textbf{Part-level editing.}
  Editing the rigid motions of individual parts swaps the motions of the man's arms while the camera orbits him, lays the zebra down, and turns the fish around.}
  \label{fig:editing}
\end{figure}

\begin{table}[!t]
  \caption{\textbf{Ablation on the control representation.}
  We compare variants of our method using the VBench-I2V Overall Score, camera control metrics and object motion metrics.
  All variants are trained with the same settings, and a cross marks a component replaced by a simpler alternative.}
  \label{tab:ablation}
  \centering
  \small
  \setlength{\tabcolsep}{4pt}
  \resizebox{\linewidth}{!}{%
  \begin{tabular}{lcccccccccccc}
    \toprule
    \textbf{Variant}
    & \begin{tabular}[c]{@{}c@{}}\textbf{Part}\\\textbf{motion}\end{tabular}
    & \begin{tabular}[c]{@{}c@{}}\textbf{Motion}\\\textbf{partition}\end{tabular}
    & \begin{tabular}[c]{@{}c@{}}\textbf{Oriented}\\\textbf{shape}\end{tabular}
    & \begin{tabular}[c]{@{}c@{}}\textbf{Color}\\\textbf{coding}\end{tabular}
    & \begin{tabular}[c]{@{}c@{}}\textbf{Continuous}\\\textbf{motion}\end{tabular}
    & \begin{tabular}[c]{@{}c@{}}\textbf{Overall}\\\textbf{Score}$\uparrow$\end{tabular}
    & \textbf{Rot.}$\downarrow$ & \textbf{Trans.}$\downarrow$ & \textbf{ObjMC}$\downarrow$
    & \textbf{EPE}$\downarrow$ & \textbf{PA-EPE}$\downarrow$ & \textbf{IG-IoU}$\uparrow$ \\
    \midrule
    \textbf{Single Gaussian}             & $\times$   & --         & \checkmark & \checkmark & \checkmark & 84.77 & 1.966 & 3.722 & 0.571 & 23.06 & 0.021 & 69.84 \\
    \textbf{Geometric partition}         & \checkmark & $\times$   & \checkmark & \checkmark & \checkmark & 84.75 & 2.111 & 3.647 & 0.525 & 13.44 & 0.017 & 75.82 \\
    \textbf{Isotropic parts}             & \checkmark & \checkmark & $\times$   & $\times$   & \checkmark & 84.46 & 2.023 & 3.542 & 0.562 & 13.84 & 0.017 & 75.93 \\
    \textbf{Uniform-color ellipsoid}     & \checkmark & \checkmark & \checkmark & $\times$   & \checkmark & 85.72 & 1.853 & 3.192 & 0.391 & 12.95 & \textbf{0.016} & 77.68 \\
    \textbf{Per-frame + Gaussian filter} & \checkmark & \checkmark & \checkmark & \checkmark & $\times$   & 85.01 & 1.916 & 3.437 & 0.498 & 13.45 & 0.018 & 77.35 \\
    \midrule
    \rowcolor{OursBlue}
    \textbf{Ours}                        & \checkmark & \checkmark & \checkmark & \checkmark & \checkmark & \textbf{86.53} & \textbf{1.677} & \textbf{2.949} & \textbf{0.322} & \textbf{12.03} & \textbf{0.016} & \textbf{80.79} \\
    \bottomrule
  \end{tabular}}
\end{table}

As shown in \cref{tab:quality,tab:control}, our method achieves the best results on all visual quality metrics and reduces the camera and object motion errors; the same holds for camera-only control on static scenes (\cref{tab:camera}), owing to training on real-world clips with diverse camera trajectories.
The qualitative results in \cref{fig:quali} further show that VerseCrafter, which reduces each object to one Gaussian, cannot steer the limbs.
In 4Director, one rigid transformation shared by the whole object controls them only coarsely, while the handles of GenCine, grouped by spatial proximity, straddle different parts, forcing points that move differently to share one rigid motion, which tends to produce artifacts.
In contrast, our method assigns a rigid motion to each part and reproduces the swing of every limb.
Under the independent camera motion of \cref{fig:camera}, SymphoMotion, 4Director and Go-with-the-Track distort the facades, whereas our method keeps them straight, as in the ground truth.
\cref{tab:signal} further shows that our method improves the control accuracy before generation, since each oriented part follows its own rigid motion.

\begin{figure}[!t]
  \centering
  \includegraphics[width=\linewidth]{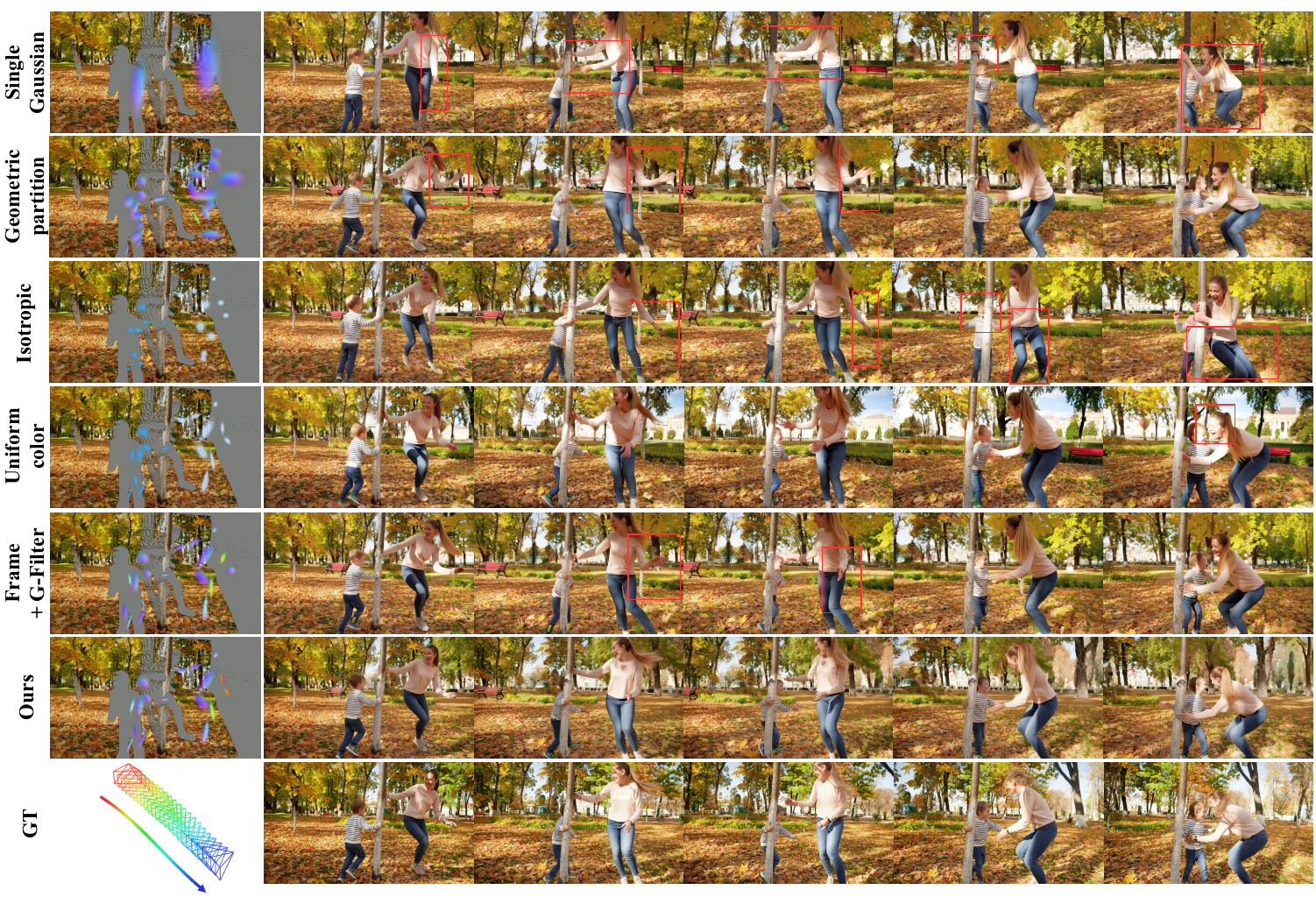}
  \caption{\textbf{Results of different ablation settings.}
  Our full model makes every part of both people follow its target motion.}
  \label{fig:ablation}
\end{figure}

\subsection{Part-level Editing}
\label{sec:editing}

We further edit the KPSs recovered from test clips as described in \cref{sec:gen}, creating motions that these clips do not contain.
Since every part is a rigid body with its own $\mathrm{SE}(3)$ trajectory, an edit only changes these rigid transformations and needs no category-specific rig.
In \cref{fig:editing}, we orbit the camera around a man while swapping and retiming the motions of his two arms, make a walking zebra lie down, and turn a swimming fish around. The generated video follows the edited camera and part trajectories.
This suggests that our model follows part motions created by editing, although it is trained only on KPSs recovered from real videos.

\subsection{Ablation Study}
\label{sec:ablation}

To analyze the key design choices of the KPS, we perform ablations on the following five aspects: (i) independently moving parts versus a single Gaussian per object, (ii) the partition by motion rigidity, (iii) the oriented shape of each part, (iv) its color coding, and (v) the continuous-time motion model.

As reported in \cref{tab:ablation}, every variant lowers both the Overall Score and the accuracy of object motion.
To isolate the contribution of parts, we collapse each object into one ellipsoid (Single Gaussian), which reduces the KPS to object-level control and causes the largest drop in object motion accuracy, confirming that the gains in \cref{sec:compare} stem from the parts.
Replacing the partition by motion rigidity with clustering on first-frame positions (Geometric partition) lowers the accuracy of part motion (higher EPE and PA-EPE), since a cluster may then span regions that move differently, forcing them to share one rigid motion.
To evaluate the oriented shape and its color coding, we replace each ellipsoid with a uniformly colored sphere (Isotropic parts) or render it in a single color (Uniform-color ellipsoid).
Both variants consistently weaken object control (higher ObjMC and EPE), as axial rotations of a part then barely change the control maps.
Smoothing the per-frame transformations with a Gaussian filter (Per-frame + Gaussian filter) also lowers the accuracy of part motion, indicating that a continuous trajectory fitted to all frames captures articulation more faithfully than filtered per-frame estimates.
\cref{fig:ablation} illustrates these failure modes: with a single Gaussian, the mother's arms and posture deviate from the target; the geometric partition drags her arm along with her torso; with isotropic parts, the child's head rotates in the wrong direction while the mother's hands and legs adopt incorrect poses; uniform-color ellipsoids yield imprecise head rotations; and the per-frame variant misplaces the mother's hands, whereas our full model follows every part.

\section{Conclusion}
\label{sec:conclusion}

We presented KinePart, a video world model with part-level 4D control, in which the camera and each part of every object follow prescribed 3D motions.
Its control signal is a KPS, which pairs a static background point cloud with oriented part ellipsoids for the object parts, each moving rigidly along a continuous-time trajectory.
We recover this state for objects of any category from monocular videos, discovering parts from the rigidity of 3D point tracks and fitting each trajectory to the member tracks of its part.
A lightweight adapter then conditions a frozen video diffusion backbone on the rendered state.
For training and evaluation, we built KineParts-106K, which annotates 106k real-world clips with captions and KPSs.
Experiments show that our method reproduces articulated motion such as swinging limbs more faithfully and keeps objects intact while achieving high visual quality.
Ablations attribute this accuracy to parts that move independently, carry rotation-coded shapes, follow continuous-time trajectories and are delimited by motion rigidity.
As the KPS is explicit and editable, it gives world simulation and video editing a direct handle on how each part of an object moves.

\flushpendingfloats
\section*{LLM Usage Statement}
Generative AI tools were used to assist with language editing, LaTeX formatting, and code debugging.
Qwen2.5-VL-72B~\cite{bai2025qwen25vltechnicalreport} captioned the clips of KineParts-106K, and Qwen3.8-27B~\cite{qwen38_27b} judged identity loss for the IG-IoU metric.
Beyond these uses, no LLM generated experimental data or scientific conclusions.
All claims, citations, implementations, and reported results were reviewed and verified by the authors, who take full responsibility for the content of this work.

\section*{Acknowledgements}
We thank the authors and open-source communities behind the models, benchmarks, and datasets that made this work possible.
Specifically, this work uses Wan2.1~\cite{wan2025wan}, Qwen3.8-27B~\cite{qwen38_27b}, VBench~\cite{huang2024vbench,huang2025vbench++}, and the RealCOD-25K dataset~\cite{zhang2026symphomotion} under Apache 2.0, and Qwen2.5-VL-72B~\cite{bai2025qwen25vltechnicalreport} under the Qwen License Agreement.
It also uses the SpatialVID dataset~\cite{wang2026spatialvid} under CC BY-NC-SA 4.0, as well as the Sekai dataset~\cite{li2026sekai} and VerseCrafter~\cite{zheng2026versecrafter} under their non-commercial research-only licenses.
The authors confirm that these non-commercial resources are used strictly for academic research purposes and not for any commercial application.

\bibliography{main,suppl}

\begin{thebibliography}{100}
\providecommand{\url}[1]{#1}
\csname url@samestyle\endcsname
\providecommand{\newblock}{\relax}
\providecommand{\bibinfo}[2]{#2}
\providecommand{\BIBentrySTDinterwordspacing}{\spaceskip=0pt\relax}
\providecommand{\BIBentryALTinterwordstretchfactor}{4}
\providecommand{\BIBentryALTinterwordspacing}{\spaceskip=\fontdimen2\font plus
\BIBentryALTinterwordstretchfactor\fontdimen3\font minus
  \fontdimen4\font\relax}
\providecommand{\BIBforeignlanguage}[2]{{%
\expandafter\ifx\csname l@#1\endcsname\relax
\typeout{** WARNING: IEEEtran.bst: No hyphenation pattern has been}%
\typeout{** loaded for the language `#1'. Using the pattern for}%
\typeout{** the default language instead.}%
\else
\language=\csname l@#1\endcsname
\fi
#2}}
\providecommand{\BIBdecl}{\relax}
\BIBdecl

\bibitem{zhu2025aether}
H.~Zhu, Y.~Wang, J.~Zhou, W.~Chang, Y.~Zhou, Z.~Li, J.~Chen, C.~Shen, J.~Pang,
  and T.~He, ``Aether: Geometric-aware unified world modeling,'' in \emph{2025
  IEEE/CVF International Conference on Computer Vision (ICCV)}.\hskip 1em plus
  0.5em minus 0.4em\relax IEEE, 2025, pp. 8535--8546.

\bibitem{chen2025deepverse}
J.~Chen, H.~Zhu, X.~He, Y.~Wang, J.~Zhou, W.~Chang, Y.~Zhou, Z.~Li, Z.~Fu,
  J.~Pang \emph{et~al.}, ``{DeepVerse}: {4D} autoregressive video generation as
  a world model,'' \emph{arXiv preprint arXiv:2506.01103}, 2025.

\bibitem{mao2025yume}
X.~Mao, S.~Lin, Z.~Li, C.~Li, W.~Peng, T.~He, J.~Pang, M.~Chi, Y.~Qiao, and
  K.~Zhang, ``Yume: An interactive world generation model,'' \emph{arXiv
  preprint arXiv:2507.17744}, 2025.

\bibitem{zheng2026versecrafter}
S.~Zheng, M.~Yin, W.~Hu, X.~Li, Y.~Shan, and Y.~Fu, ``{VerseCrafter}: Dynamic
  realistic video world model with {4D} geometric control,'' in
  \emph{Proceedings of the IEEE/CVF Conference on Computer Vision and Pattern
  Recognition}, 2026, pp. 40\,277--40\,290.

\bibitem{huang2025voyager}
T.~Huang, W.~Zheng, T.~Wang, Y.~Liu, Z.~Wang, J.~Wu, J.~Jiang, H.~Li, R.~Lau,
  W.~Zuo \emph{et~al.}, ``Voyager: Long-range and world-consistent video
  diffusion for explorable {3D} scene generation,'' \emph{ACM Transactions on
  Graphics (TOG)}, vol.~44, no.~6, pp. 1--15, 2025.

\bibitem{gu2026worldcraft}
B.~Gu, T.~Wu, Y.~Yuan, J.~Liu, X.~Lu, D.~Du, J.~Zhang, J.~Lai, S.~Yang, X.~Zhao
  \emph{et~al.}, ``{WorldCraft}: From camera navigation to object manipulation
  in interactive video world models,'' \emph{arXiv preprint arXiv:2605.25077},
  2026.

\bibitem{wang2024motionctrl}
Z.~Wang, Z.~Yuan, X.~Wang, Y.~Li, T.~Chen, M.~Xia, P.~Luo, and Y.~Shan,
  ``{MotionCtrl}: A unified and flexible motion controller for video
  generation,'' in \emph{ACM SIGGRAPH 2024 Conference Papers}, 2024, pp. 1--11.

\bibitem{he2024cameractrl}
H.~He, Y.~Xu, Y.~Guo, G.~Wetzstein, B.~Dai, H.~Li, and C.~Yang, ``{CameraCtrl}:
  Enabling camera control for text-to-video generation,'' \emph{arXiv preprint
  arXiv:2404.02101}, 2024.

\bibitem{yu2024viewcrafter}
W.~Yu, J.~Xing, L.~Yuan, W.~Hu, X.~Li, Z.~Huang, X.~Gao, T.-T. Wong, Y.~Shan,
  and Y.~Tian, ``{ViewCrafter}: Taming video diffusion models for high-fidelity
  novel view synthesis,'' \emph{arXiv preprint arXiv:2409.02048}, 2024.

\bibitem{ren2025gen3c}
X.~Ren, T.~Shen, J.~Huang, H.~Ling, Y.~Lu, M.~Nimier-David, T.~M{\"u}ller,
  A.~Keller, S.~Fidler, and J.~Gao, ``{GEN3C}: {3D}-informed world-consistent
  video generation with precise camera control,'' in \emph{2025 IEEE/CVF
  Conference on Computer Vision and Pattern Recognition (CVPR)}.\hskip 1em plus
  0.5em minus 0.4em\relax IEEE, 2025, pp. 6121--6132.

\bibitem{yin2023dragnuwa}
S.~Yin, C.~Wu, J.~Liang, J.~Shi, H.~Li, G.~Ming, and N.~Duan, ``{DragNUWA}:
  Fine-grained control in video generation by integrating text, image, and
  trajectory,'' \emph{arXiv preprint arXiv:2308.08089}, 2023.

\bibitem{shi2024motion}
X.~Shi, Z.~Huang, F.-Y. Wang, W.~Bian, D.~Li, Y.~Zhang, M.~Zhang, K.~C. Cheung,
  S.~See, H.~Qin \emph{et~al.}, ``{Motion-I2V}: Consistent and controllable
  image-to-video generation with explicit motion modeling,'' in \emph{ACM
  SIGGRAPH 2024 Conference Papers}, 2024, pp. 1--11.

\bibitem{wang2024boximator}
J.~Wang, Y.~Zhang, J.~Zou, Y.~Zeng, G.~Wei, L.~Yuan, and H.~Li, ``Boximator:
  Generating rich and controllable motions for video synthesis,'' \emph{arXiv
  preprint arXiv:2402.01566}, 2024.

\bibitem{meng2026orthomotion}
Z.~Meng, ``{OrthoMotion}: Disentangling camera and subject motion via geometry
  semantics orthogonal attention,'' \emph{arXiv preprint arXiv:2606.22835},
  2026.

\bibitem{liu2026moright}
S.~Liu, X.~Ren, T.~Shen, H.~Ling, S.~Gupta, S.~Wang, S.~Fidler, and J.~Gao,
  ``{MoRight}: Motion control done right,'' in \emph{European Conference on
  Computer Vision}.\hskip 1em plus 0.5em minus 0.4em\relax Springer, 2026, pp.
  100--119.

\bibitem{shuai2025free}
X.~Shuai, H.~Ding, Z.~Qin, H.~Luo, X.~Ma, and D.~Tao, ``Free-form motion
  control: Controlling the {6D} poses of camera and objects in video
  generation,'' in \emph{2025 IEEE/CVF International Conference on Computer
  Vision (ICCV)}.\hskip 1em plus 0.5em minus 0.4em\relax IEEE, 2025, pp.
  12\,449--12\,458.

\bibitem{wang2025cinemaster}
Q.~Wang, Y.~Luo, X.~Shi, X.~Jia, H.~Lu, T.~Xue, X.~Wang, P.~Wan, D.~Zhang, and
  K.~Gai, ``{CineMaster}: A {3D}-aware and controllable framework for cinematic
  text-to-video generation,'' in \emph{Proceedings of the Special Interest
  Group on Computer Graphics and Interactive Techniques Conference Conference
  Papers}, 2025, pp. 1--10.

\bibitem{zhang2026symphomotion}
G.~Zhang, Y.~Chen, X.~Xiang, J.~Huang, Z.~Wang, and L.~Jiang, ``{SymphoMotion}:
  Joint control of camera motion and object dynamics for coherent video
  generation,'' in \emph{Proceedings of the IEEE/CVF Conference on Computer
  Vision and Pattern Recognition}, 2026, pp. 11\,127--11\,137.

\bibitem{wang2026kepler4d}
F.~Wang, B.~Duan, J.~Wu, G.~Liu, and Y.~Yan, ``{Kepler4D}: Controllable future
  video generation via {4D} scene state evolution,'' \emph{arXiv preprint
  arXiv:2610.04152}, 2026.

\bibitem{cao20264director}
W.~Cao, H.~Zhang, V.~Voleti, Y.~Wu, S.~Vainer, M.~Boss, Y.~Liu \emph{et~al.},
  ``{4Director}: Controlling video world models with rigid {3D} geometry,''
  \emph{arXiv preprint arXiv:2610.02160}, 2026.

\bibitem{geng2025motion}
D.~Geng, C.~Herrmann, J.~Hur, F.~Cole, S.~Zhang, T.~Pfaff, T.~Lopez-Guevara,
  Y.~Aytar, M.~Rubinstein, C.~Sun \emph{et~al.}, ``Motion prompting:
  Controlling video generation with motion trajectories,'' in \emph{2025
  IEEE/CVF Conference on Computer Vision and Pattern Recognition (CVPR)}.\hskip
  1em plus 0.5em minus 0.4em\relax IEEE, 2025, pp. 1--12.

\bibitem{wang2025ati}
A.~Wang, H.~Huang, J.~Z. Fang, Y.~Yang, and C.~Ma, ``{ATI}: Any trajectory
  instruction for controllable video generation,'' \emph{arXiv preprint
  arXiv:2505.22944}, 2025.

\bibitem{chu2026wan}
R.~Chu, Y.~He, Z.~Chen, S.~Zhang, X.~Xu, D.~WANG, H.~Yi, X.~Liu, H.~Zhao,
  Y.~Liu \emph{et~al.}, ``{Wan-Move}: Motion-controllable video generation via
  latent trajectory guidance,'' \emph{Advances in Neural Information Processing
  Systems}, vol.~38, pp. 404--432, 2026.

\bibitem{gu2025diffusion}
Z.~Gu, R.~Yan, J.~Lu, P.~Li, Z.~Dou, C.~Si, Z.~Dong, Q.~Liu, C.~Lin, Z.~Liu
  \emph{et~al.}, ``{Diffusion as Shader}: {3D}-aware video diffusion for
  versatile video generation control,'' in \emph{Proceedings of the Special
  Interest Group on Computer Graphics and Interactive Techniques Conference
  Conference Papers}, 2025, pp. 1--12.

\bibitem{namekata2026go}
K.~Namekata, Y.~Kant, Z.~Liu, R.~Burgert, Y.~Xu, K.~H. Lin, E.~Steven,
  J.~Philip, L.~Ma, A.~Vedaldi \emph{et~al.}, ``{Go-with-the-Track}: Video
  compositing and motion control with point tracking,'' in \emph{Proceedings of
  the Special Interest Group on Computer Graphics and Interactive Techniques
  Conference Conference Papers}, 2026, pp. 1--12.

\bibitem{hu2024animate}
L.~Hu, ``{Animate Anyone}: Consistent and controllable image-to-video synthesis
  for character animation,'' in \emph{Proceedings of the IEEE/CVF conference on
  computer vision and pattern recognition}, 2024, pp. 8153--8163.

\bibitem{zhu2024champ}
S.~Zhu, J.~L. Chen, Z.~Dai, Z.~Dong, Y.~Xu, X.~Cao, Y.~Yao, H.~Zhu, and S.~Zhu,
  ``Champ: Controllable and consistent human image animation with {3D}
  parametric guidance,'' in \emph{European Conference on Computer
  Vision}.\hskip 1em plus 0.5em minus 0.4em\relax Springer, 2024, pp. 145--162.

\bibitem{cao2025uni3c}
C.~Cao, J.~Zhou, S.~Li, J.~Liang, C.~Yu, F.~Wang, X.~Xue, and Y.~Fu, ``{Uni3C}:
  Unifying precisely {3D}-enhanced camera and human motion controls for video
  generation,'' in \emph{Proceedings of the SIGGRAPH Asia 2025 Conference
  Papers}, 2025, pp. 1--12.

\bibitem{tan2026unimoca}
L.~Tan, Y.~Chen, H.~Zhang, L.~Qian, F.~Li, and B.~Ni, ``{UniMoCa}: Unifying
  motion and camera controls as visual proxies for faithful human video
  generation,'' \emph{arXiv preprint arXiv:2608.01944}, 2026.

\bibitem{chen2025perception}
Y.~Chen, Y.~Men, Y.~Yao, M.~Cui, and L.~Bo, ``{Perception-as-Control}:
  Fine-grained controllable image animation with {3D}-aware motion
  representation,'' in \emph{2025 IEEE/CVF International Conference on Computer
  Vision (ICCV)}.\hskip 1em plus 0.5em minus 0.4em\relax IEEE, 2025, pp.
  14\,380--14\,389.

\bibitem{zhang2026generative}
J.~Zhang, C.~Yang, N.~Guruprasad, V.~Banerjee, T.-T. Nguyen, A.~Yuille, and
  A.~Bhattad, ``Generative cinematographer: Composing camera and object motion
  in {3D},'' \emph{arXiv preprint arXiv:2610.02180}, 2026.

\bibitem{zhang2026stable}
H.~Zhang, C.-H. Yao, S.~Donn{\'e}, N.~Ahuja, and V.~Jampani, ``{Stable Part
  Diffusion 4D}: Multi-view {RGB} and kinematic parts video generation,''
  \emph{Advances in Neural Information Processing Systems}, vol.~38, pp.
  114\,172--114\,195, 2026.

\bibitem{cheng2026mose3}
J.~Cheng, Z.~Li, T.~Xia, R.~Cai, Y.~Du, and Q.~Wang, ``{MoSE3}: Learning
  world-space {SE(3)} at every pixel,'' \emph{arXiv preprint arXiv:2610.03716},
  2026.

\bibitem{li2024dragapart}
R.~Li, C.~Zheng, C.~Rupprecht, and A.~Vedaldi, ``{DragAPart}: Learning a
  part-level motion prior for articulated objects,'' in \emph{European
  Conference on Computer Vision}.\hskip 1em plus 0.5em minus 0.4em\relax
  Springer, 2024, pp. 165--183.

\bibitem{li2025puppet}
------, ``{Puppet-Master}: Scaling interactive video generation as a motion
  prior for part-level dynamics,'' in \emph{2025 IEEE/CVF International
  Conference on Computer Vision (ICCV)}.\hskip 1em plus 0.5em minus 0.4em\relax
  IEEE, 2025, pp. 13\,405--13\,415.

\bibitem{wan2025wan}
T.~Wan, A.~Wang, B.~Ai, B.~Wen, C.~Mao, C.-W. Xie, D.~Chen, F.~Yu, H.~Zhao,
  J.~Yang \emph{et~al.}, ``Wan: Open and advanced large-scale video generative
  models,'' \emph{arXiv preprint arXiv:2503.20314}, 2025.

\bibitem{bahmani2025vd3d}
S.~Bahmani, I.~Skorokhodov, A.~Siarohin, W.~Menapace, G.~Qian, M.~Vasilkovsky,
  H.-Y. Lee, C.~Wang, J.~Zou, A.~Tagliasacchi \emph{et~al.}, ``{VD3D}: Taming
  large video diffusion transformers for {3D} camera control,'' in
  \emph{International Conference on Learning Representations}, vol. 2025, 2025,
  pp. 66\,712--66\,737.

\bibitem{bahmani2025ac3d}
S.~Bahmani, I.~Skorokhodov, G.~Qian, A.~Siarohin, W.~Menapace, A.~Tagliasacchi,
  D.~B. Lindell, and S.~Tulyakov, ``{AC3D}: Analyzing and improving {3D} camera
  control in video diffusion transformers,'' in \emph{2025 IEEE/CVF Conference
  on Computer Vision and Pattern Recognition (CVPR)}.\hskip 1em plus 0.5em
  minus 0.4em\relax IEEE, 2025, pp. 22\,875--22\,889.

\bibitem{he2025cameractrl}
H.~He, C.~Yang, S.~Lin, Y.~Xu, M.~Wei, L.~Gui, Q.~Zhao, G.~Wetzstein, L.~Jiang,
  and H.~Li, ``{CameraCtrl II}: Dynamic scene exploration via camera-controlled
  video diffusion models,'' in \emph{2025 IEEE/CVF International Conference on
  Computer Vision (ICCV)}.\hskip 1em plus 0.5em minus 0.4em\relax IEEE, 2025,
  pp. 13\,416--13\,426.

\bibitem{li2025realcam}
T.~Li, G.~Zheng, R.~Jiang, S.~Zhan, T.~Wu, Y.~Lu, Y.~Lin, C.~Deng, Y.~Xiong,
  M.~Chen \emph{et~al.}, ``{RealCam-I2V}: Real-world image-to-video generation
  with interactive complex camera control,'' in \emph{2025 IEEE/CVF
  International Conference on Computer Vision (ICCV)}.\hskip 1em plus 0.5em
  minus 0.4em\relax IEEE, 2025, pp. 28\,785--28\,796.

\bibitem{xu2024camco}
D.~Xu, W.~Nie, C.~Liu, S.~Liu, J.~Kautz, Z.~Wang, and A.~Vahdat, ``{CamCo}:
  Camera-controllable {3D}-consistent image-to-video generation,'' \emph{arXiv
  preprint arXiv:2406.02509}, 2024.

\bibitem{zheng2024cami2v}
G.~Zheng, T.~Li, R.~Jiang, Y.~Lu, T.~Wu, and X.~Li, ``{CamI2V}:
  Camera-controlled image-to-video diffusion model,'' \emph{arXiv preprint
  arXiv:2410.15957}, 2024.

\bibitem{kuang2024collaborative}
Z.~Kuang, S.~Cai, H.~He, Y.~Xu, H.~Li, L.~J. Guibas, and G.~Wetzstein,
  ``Collaborative video diffusion: Consistent multi-video generation with
  camera control,'' \emph{Advances in Neural Information Processing Systems},
  vol.~37, pp. 16\,240--16\,271, 2024.

\bibitem{bai2025syncammaster}
J.~Bai, M.~Xia, X.~Wang, Z.~Yuan, Z.~Liu, H.~Hu, P.~Wan, and D.~Zhang,
  ``{SynCamMaster}: Synchronizing multi-camera video generation from diverse
  viewpoints,'' in \emph{International Conference on Learning Representations},
  vol. 2025, 2025, pp. 58\,038--58\,060.

\bibitem{wang2026epic}
Z.~Wang, J.~Cho, J.~Li, H.~Lin, J.~Yoon, Y.~Zhang, and M.~Bansal, ``{EPiC}:
  Efficient video camera control learning with precise anchor-video guidance,''
  in \emph{Forty-third International Conference on Machine Learning}, 2026.

\bibitem{zhang2025recapture}
D.~J. Zhang, R.~Paiss, S.~Zada, N.~Karnad, D.~E. Jacobs, Y.~Pritch, I.~Mosseri,
  M.~Z. Shou, N.~Wadhwa, and N.~Ruiz, ``{ReCapture}: Generative video camera
  controls for user-provided videos using masked video fine-tuning,'' in
  \emph{2025 IEEE/CVF Conference on Computer Vision and Pattern Recognition
  (CVPR)}.\hskip 1em plus 0.5em minus 0.4em\relax IEEE, 2025, pp. 2050--2062.

\bibitem{yu2025trajectorycrafter}
M.~Yu, W.~Hu, J.~Xing, and Y.~Shan, ``{TrajectoryCrafter}: Redirecting camera
  trajectory for monocular videos via diffusion models,'' in \emph{2025
  IEEE/CVF International Conference on Computer Vision (ICCV)}.\hskip 1em plus
  0.5em minus 0.4em\relax IEEE, 2025, pp. 100--111.

\bibitem{zhang2025tora}
Z.~Zhang, J.~Liao, M.~Li, Z.~Dai, B.~Qiu, S.~Zhu, L.~Qin, and W.~Wang, ``Tora:
  Trajectory-oriented diffusion transformer for video generation,'' in
  \emph{2025 IEEE/CVF Conference on Computer Vision and Pattern Recognition
  (CVPR)}.\hskip 1em plus 0.5em minus 0.4em\relax IEEE, 2025, pp. 2063--2073.

\bibitem{wu2024draganything}
W.~Wu, Z.~Li, Y.~Gu, R.~Zhao, Y.~He, D.~J. Zhang, M.~Z. Shou, Y.~Li, T.~Gao,
  and D.~Zhang, ``{DragAnything}: Motion control for anything using entity
  representation,'' in \emph{European Conference on Computer Vision}.\hskip 1em
  plus 0.5em minus 0.4em\relax Springer, 2024, pp. 331--348.

\bibitem{niu2024mofa}
M.~Niu, X.~Cun, X.~Wang, Y.~Zhang, Y.~Shan, and Y.~Zheng, ``{MOFA-Video}:
  Controllable image animation via generative motion field adaptions in frozen
  image-to-video diffusion model,'' in \emph{European conference on computer
  vision}.\hskip 1em plus 0.5em minus 0.4em\relax Springer, 2024, pp. 111--128.

\bibitem{burgert2025go}
R.~Burgert, Y.~Xu, W.~Xian, O.~Pilarski, P.~Clausen, M.~He, L.~Ma, Y.~Deng,
  L.~Li, M.~Mousavi \emph{et~al.}, ``{Go-with-the-Flow}: Motion-controllable
  video diffusion models using real-time warped noise,'' in \emph{2025 IEEE/CVF
  Conference on Computer Vision and Pattern Recognition (CVPR)}.\hskip 1em plus
  0.5em minus 0.4em\relax IEEE, 2025, pp. 13--23.

\bibitem{zhou2025trackgo}
H.~Zhou, C.~Wang, R.~Nie, J.~Liu, D.~Yu, Q.~Yu, and C.~Wang, ``{TrackGo}: A
  flexible and efficient method for controllable video generation,'' in
  \emph{Proceedings of the AAAI Conference on Artificial Intelligence},
  vol.~39, no.~10, 2025, pp. 10\,743--10\,751.

\bibitem{li2025magicmotion}
Q.~Li, Z.~Xing, R.~Wang, H.~Zhang, Q.~Dai, and Z.~Wu, ``{MagicMotion}:
  Controllable video generation with dense-to-sparse trajectory guidance,'' in
  \emph{2025 IEEE/CVF International Conference on Computer Vision
  (ICCV)}.\hskip 1em plus 0.5em minus 0.4em\relax IEEE, 2025, pp.
  12\,112--12\,123.

\bibitem{jain2024peekaboo}
Y.~Jain, A.~Nasery, V.~Vineet, and H.~Behl, ``Peekaboo: Interactive video
  generation via masked-diffusion,'' in \emph{2024 IEEE/CVF Conference on
  Computer Vision and Pattern Recognition (CVPR)}.\hskip 1em plus 0.5em minus
  0.4em\relax IEEE, 2024, pp. 8079--8088.

\bibitem{ma2024trailblazer}
W.-D.~K. Ma, J.~P. Lewis, and W.~B. Kleijn, ``{TrailBlazer}: Trajectory control
  for diffusion-based video generation,'' in \emph{SIGGRAPH Asia 2024
  Conference Papers}, 2024, pp. 1--11.

\bibitem{qiu2024freetraj}
H.~Qiu, Z.~Chen, Z.~Wang, Y.~He, M.~Xia, and Z.~Liu, ``{FreeTraj}: Tuning-free
  trajectory control in video diffusion models,'' \emph{arXiv preprint
  arXiv:2406.16863}, 2024.

\bibitem{yang2024direct}
S.~Yang, L.~Hou, H.~Huang, C.~Ma, P.~Wan, D.~Zhang, X.~Chen, and J.~Liao,
  ``{Direct-a-Video}: Customized video generation with user-directed camera
  movement and object motion,'' in \emph{ACM SIGGRAPH 2024 Conference Papers},
  2024, pp. 1--12.

\bibitem{wang2025levitor}
H.~Wang, H.~Ouyang, Q.~Wang, W.~Wang, K.~L. Cheng, Q.~Chen, Y.~Shen, and
  L.~Wang, ``{LeviTor}: {3D} trajectory oriented image-to-video synthesis,'' in
  \emph{2025 IEEE/CVF Conference on Computer Vision and Pattern Recognition
  (CVPR)}.\hskip 1em plus 0.5em minus 0.4em\relax IEEE, 2025, pp.
  12\,490--12\,500.

\bibitem{wang2026objctrl}
Z.~Wang, Y.~Lan, S.~Zhou, and C.~C. Loy, ``{ObjCtrl-2.5D}: Training-free object
  control with camera poses,'' \emph{International Journal of Computer Vision},
  vol. 134, no.~5, p. 249, 2026.

\bibitem{fu20253dtrajmaster}
X.~Fu, X.~Liu, X.~Wang, S.~Peng, M.~Xia, X.~Shi, Z.~Yuan, P.~Wan, D.~Zhang, and
  D.~Lin, ``{3DTrajMaster}: Mastering {3D} trajectory for multi-entity motion
  in video generation,'' in \emph{International Conference on Learning
  Representations}, vol. 2025, 2025, pp. 6680--6693.

\bibitem{zhang2025motionpro}
Z.~Zhang, F.~Long, Z.~Qiu, Y.~Pan, W.~Liu, T.~Yao, and T.~Mei, ``{MotionPro}: A
  precise motion controller for image-to-video generation,'' in \emph{2025
  IEEE/CVF Conference on Computer Vision and Pattern Recognition (CVPR)}.\hskip
  1em plus 0.5em minus 0.4em\relax IEEE, 2025, pp. 27\,957--27\,967.

\bibitem{zhang2024mimicmotion}
Y.~Zhang, J.~Gu, L.-W. Wang, H.~Wang, J.~Cheng, Y.~Zhu, and F.~Zou,
  ``{MimicMotion}: High-quality human motion video generation with
  confidence-aware pose guidance,'' \emph{arXiv preprint arXiv:2406.19680},
  2024.

\bibitem{siarohin2021motion}
A.~Siarohin, O.~J. Woodford, J.~Ren, M.~Chai, and S.~Tulyakov, ``Motion
  representations for articulated animation,'' \emph{arXiv preprint
  arXiv:2104.11280}, 2021.

\bibitem{zheng2026vidcraft3}
S.~Zheng, Z.~Peng, Y.~Zhou, Y.~Zhu, H.~Xu, X.~Huang, and Y.~Fu, ``{VidCraft3}:
  Camera, object, and lighting control for image-to-video generation,''
  \emph{IEEE Transactions on Visualization and Computer Graphics}, 2026.

\bibitem{yin2026holo}
X.~Yin, W.~Sun, J.~Yuan, Z.~Liu, Y.~Chen, W.~Li, D.~Kai, C.~Wang, and X.~Sun,
  ``{Holo-World}: Unified camera, object and weather control for video world
  model,'' \emph{arXiv preprint arXiv:2606.20083}, 2026.

\bibitem{wang2026worlddirector}
H.~Wang, H.~Ouyang, Q.~Wang, W.~Wang, Q.~Bai, K.~L. Cheng, Y.~Yu, Y.~Li,
  Y.~Meng, Z.~Liu \emph{et~al.}, ``{WorldDirector}: Building controllable world
  simulators with persistent dynamic memory,'' \emph{arXiv preprint
  arXiv:2607.02517}, 2026.

\bibitem{li2025image}
Y.~Li, X.~Wang, Z.~Zhang, Z.~Wang, Z.~Yuan, L.~Xie, Y.~Shan, and Y.~Zou,
  ``{Image Conductor}: Precision control for interactive video synthesis,'' in
  \emph{Proceedings of the AAAI Conference on Artificial Intelligence},
  vol.~39, no.~5, 2025, pp. 5031--5038.

\bibitem{feng2025i2vcontrol}
W.~Feng, T.~Qi, J.~Liu, M.~Sun, P.~Tu, T.~Ma, F.~Dai, S.~Zhao, S.~Zhou, and
  Q.~He, ``{I2VControl}: Disentangled and unified video motion synthesis
  control,'' in \emph{2025 IEEE/CVF International Conference on Computer Vision
  (ICCV)}.\hskip 1em plus 0.5em minus 0.4em\relax IEEE, 2025, pp.
  14\,051--14\,060.

\bibitem{shin2026motionstream}
J.~Shin, Z.~Li, R.~Zhang, J.-Y. Zhu, J.~Park, E.~Shechtman, and X.~Huang,
  ``{MotionStream}: Real-time video generation with interactive motion
  controls,'' in \emph{International Conference on Learning Representations},
  vol. 2026, 2026, pp. 7381--7406.

\bibitem{xing2025motioncanvas}
J.~Xing, L.~Mai, C.~Ham, J.~Huang, A.~Mahapatra, C.-W. Fu, T.-T. Wong, and
  F.~Liu, ``{MotionCanvas}: Cinematic shot design with controllable
  image-to-video generation,'' in \emph{Proceedings of the Special Interest
  Group on Computer Graphics and Interactive Techniques Conference Conference
  Papers}, 2025, pp. 1--11.

\bibitem{kizil2026lamp}
M.~B. Kizil, E.~Sanli, N.~J. Mitra, E.~Erdem, A.~Erdem, and D.~Ceylan,
  ``{LAMP}: Language-assisted motion planning for controllable video
  generation,'' in \emph{Proceedings of the IEEE/CVF Conference on Computer
  Vision and Pattern Recognition}, 2026, pp. 12\,829--12\,838.

\bibitem{vu2026track}
L.~Vu, T.~Ngo, A.~Karnewar, A.~Habibian, B.-S. Hua, H.~Bui, M.~H. Nguyen, and
  P.~Nguyen-Ha, ``Track the noise, move the world: {3D}-grounded
  motion-consistent noise for controllable video generation,'' \emph{arXiv
  preprint arXiv:2607.02798}, 2026.

\bibitem{li20264dstreamctrl}
S.~Li, C.~Lin, Z.~Liu, Y.~Tang, J.~Ou, R.~Chen, and Y.~Zhu, ``{4DStreamCtrl}:
  Interactive video generation with online {4D} control,'' \emph{arXiv preprint
  arXiv:2608.25479}, 2026.

\bibitem{zhang2025i2v3d}
Z.~Zhang, D.~Chen, and J.~Liao, ``{I2V3D}: Controllable image-to-video
  generation with {3D} guidance,'' in \emph{2025 IEEE/CVF International
  Conference on Computer Vision (ICCV)}.\hskip 1em plus 0.5em minus 0.4em\relax
  IEEE, 2025, pp. 13\,360--13\,371.

\bibitem{hu2026preserve}
Z.~Hu, W.~Sun, X.~Yin, J.~Yuan, C.~Wang, H.~Li, K.~Zhan, and X.~Sun,
  ``Preserve, reveal, expand: Faithful {4D} video editing with region-aware
  conditioning,'' \emph{arXiv preprint arXiv:2605.20961}, 2026.

\bibitem{li2025megasam}
Z.~Li, R.~Tucker, F.~Cole, Q.~Wang, L.~Jin, V.~Ye, A.~Kanazawa, A.~Holynski,
  and N.~Snavely, ``{MegaSaM}: Accurate, fast, and robust structure and motion
  from casual dynamic videos,'' in \emph{2025 IEEE/CVF Conference on Computer
  Vision and Pattern Recognition (CVPR)}.\hskip 1em plus 0.5em minus
  0.4em\relax IEEE, 2025, pp. 10\,486--10\,496.

\bibitem{liu2024grounding}
S.~Liu, Z.~Zeng, T.~Ren, F.~Li, H.~Zhang, J.~Yang, Q.~Jiang, C.~Li, J.~Yang,
  H.~Su \emph{et~al.}, ``{Grounding DINO}: Marrying {DINO} with grounded
  pre-training for open-set object detection,'' in \emph{European conference on
  computer vision}.\hskip 1em plus 0.5em minus 0.4em\relax Springer, 2024, pp.
  38--55.

\bibitem{ravi2025sam}
N.~Ravi, V.~Gabeur, Y.-T. Hu, R.~Hu, C.~Ryali, T.~Ma, H.~Khedr, R.~R{\"a}dle,
  C.~Rolland, L.~Gustafson \emph{et~al.}, ``{SAM 2}: Segment anything in images
  and videos,'' in \emph{International Conference on Learning Representations},
  vol. 2025, 2025, pp. 28\,085--28\,128.

\bibitem{zhang2026tapip3d}
B.~Zhang, L.~Ke, A.~Harley, and K.~Fragkiadaki, ``{TAPIP3D}: Tracking any point
  in persistent {3D} geometry,'' \emph{Advances in Neural Information
  Processing Systems}, vol.~38, pp. 135\,284--135\,303, 2026.

\bibitem{zeng2022smoothnet}
A.~Zeng, L.~Yang, X.~Ju, J.~Li, J.~Wang, and Q.~Xu, ``{SmoothNet}: A
  plug-and-play network for refining human poses in videos,'' in \emph{European
  Conference on Computer Vision}.\hskip 1em plus 0.5em minus 0.4em\relax
  Springer, 2022, pp. 625--642.

\bibitem{furgale2015continuous}
P.~Furgale, C.~H. Tong, T.~D. Barfoot, and G.~Sibley, ``Continuous-time batch
  trajectory estimation using temporal basis functions,'' \emph{The
  International Journal of Robotics Research}, vol.~34, no.~14, pp. 1688--1710,
  2015.

\bibitem{li2026sekai}
Z.~Li, C.~Li, X.~Mao, S.~Lin, M.~Li, S.~Zhao, Z.~Xu, X.~Li, Y.~Feng, J.~Sun
  \emph{et~al.}, ``Sekai: A video dataset towards world exploration,''
  \emph{Advances in Neural Information Processing Systems}, vol.~38, 2026.

\bibitem{wang2026spatialvid}
J.~Wang, Y.~Yuan, R.~Zheng, Y.~Lin, J.~Gao, L.-Z. Chen, Y.~Bao, C.~Zeng,
  Y.~Zhou, X.-X. Long \emph{et~al.}, ``{SpatialVID}: A large-scale video
  dataset with spatial annotations,'' in \emph{Proceedings of the IEEE/CVF
  Conference on Computer Vision and Pattern Recognition}, 2026, pp.
  42\,592--42\,603.

\bibitem{bai2025qwen25vltechnicalreport}
\BIBentryALTinterwordspacing
S.~Bai, K.~Chen, X.~Liu, J.~Wang, W.~Ge, S.~Song, K.~Dang, P.~Wang, S.~Wang,
  J.~Tang, H.~Zhong, Y.~Zhu, M.~Yang, Z.~Li, J.~Wan, P.~Wang, W.~Ding, Z.~Fu,
  Y.~Xu, J.~Ye, X.~Zhang, T.~Xie, Z.~Cheng, H.~Zhang, Z.~Yang, H.~Xu, and
  J.~Lin, ``{Qwen2.5-VL} technical report,'' 2025. [Online]. Available:
  \url{https://arxiv.org/abs/2502.13923}
\BIBentrySTDinterwordspacing

\bibitem{agarwal2026cosmos}
N.~Agarwal, A.~Ali, J.~Allen, M.~Antolini, A.~Aubame, A.~Azzolini, J.~Bai,
  M.~Bala, Y.~Balaji, J.~Bapst \emph{et~al.}, ``Cosmos 3: Omnimodal world
  models for physical {AI},'' \emph{arXiv preprint arXiv:2606.02800}, 2026.

\bibitem{kanazawa2018end}
A.~Kanazawa, M.~J. Black, D.~W. Jacobs, and J.~Malik, ``End-to-end recovery of
  human shape and pose,'' in \emph{2018 IEEE/CVF Conference on Computer Vision
  and Pattern Recognition}.\hskip 1em plus 0.5em minus 0.4em\relax IEEE, 2018,
  pp. 7122--7131.

\bibitem{liu2025timestep}
F.~Liu, S.~Zhang, X.~Wang, Y.~Wei, H.~Qiu, Y.~Zhao, Y.~Zhang, Q.~Ye, and
  F.~Wan, ``Timestep embedding tells: It’s time to cache for video diffusion
  model,'' in \emph{2025 IEEE/CVF Conference on Computer Vision and Pattern
  Recognition (CVPR)}.\hskip 1em plus 0.5em minus 0.4em\relax IEEE, 2025, pp.
  7353--7363.

\bibitem{kingma2014adam}
D.~P. Kingma and J.~Ba, ``Adam: A method for stochastic optimization,''
  \emph{arXiv preprint arXiv:1412.6980}, 2014.

\bibitem{huang2024vbench}
Z.~Huang, Y.~He, J.~Yu, F.~Zhang, C.~Si, Y.~Jiang, Y.~Zhang, T.~Wu, Q.~Jin,
  N.~Chanpaisit \emph{et~al.}, ``{VBench}: Comprehensive benchmark suite for
  video generative models,'' in \emph{2024 IEEE/CVF Conference on Computer
  Vision and Pattern Recognition (CVPR)}.\hskip 1em plus 0.5em minus
  0.4em\relax IEEE, 2024, pp. 21\,807--21\,818.

\bibitem{huang2025vbench++}
Z.~Huang, F.~Zhang, X.~Xu, Y.~He, J.~Yu, Z.~Dong, Q.~Ma, N.~Chanpaisit, C.~Si,
  Y.~Jiang \emph{et~al.}, ``{VBench++}: Comprehensive and versatile benchmark
  suite for video generative models,'' \emph{IEEE Transactions on Pattern
  Analysis and Machine Intelligence}, 2025.

\bibitem{heusel2017gans}
M.~Heusel, H.~Ramsauer, T.~Unterthiner, B.~Nessler, and S.~Hochreiter, ``{GANs}
  trained by a two time-scale update rule converge to a local {Nash}
  equilibrium,'' \emph{Advances in neural information processing systems},
  vol.~30, 2017.

\bibitem{unterthiner2018towards}
T.~Unterthiner, S.~Van~Steenkiste, K.~Kurach, R.~Marinier, M.~Michalski, and
  S.~Gelly, ``Towards accurate generative models of video: A new metric \&
  challenges,'' \emph{arXiv preprint arXiv:1812.01717}, 2018.

\bibitem{karaev2025cotracker3}
N.~Karaev, Y.~Makarov, J.~Wang, N.~Neverova, A.~Vedaldi, and C.~Rupprecht,
  ``{CoTracker3}: Simpler and better point tracking by pseudo-labeling real
  videos,'' in \emph{2025 IEEE/CVF International Conference on Computer Vision
  (ICCV)}.\hskip 1em plus 0.5em minus 0.4em\relax IEEE, 2025, pp. 1--10.

\bibitem{doersch2022tap}
C.~Doersch, A.~Gupta, L.~Markeeva, A.~Recasens, L.~Smaira, Y.~Aytar,
  J.~Carreira, A.~Zisserman, and Y.~Yang, ``{TAP-Vid}: A benchmark for tracking
  any point in a video,'' \emph{Advances in Neural Information Processing
  Systems}, vol.~35, pp. 13\,610--13\,626, 2022.

\bibitem{wang2025shape}
Q.~Wang, V.~Ye, H.~Gao, W.~Zeng, J.~Austin, Z.~Li, and A.~Kanazawa, ``{Shape of
  Motion}: {4D} reconstruction from a single video,'' in \emph{2025 IEEE/CVF
  International Conference on Computer Vision (ICCV)}.\hskip 1em plus 0.5em
  minus 0.4em\relax IEEE, 2025, pp. 9660--9672.

\bibitem{koppula2024tapvid}
S.~Koppula, I.~Rocco, Y.~Yang, J.~Heyward, J.~Carreira, A.~Zisserman,
  G.~Brostow, and C.~Doersch, ``{TAPVid-3D}: A benchmark for tracking any point
  in {3D},'' \emph{Advances in Neural Information Processing Systems}, vol.~37,
  pp. 82\,149--82\,165, 2024.

\bibitem{qwen38_27b}
\BIBentryALTinterwordspacing
{Qwen Team}, ``{Qwen3.8-27B},'' Hugging Face model card, Aug. 2026. [Online].
  Available: \url{https://huggingface.co/Qwen/Qwen3.8-27B}
\BIBentrySTDinterwordspacing

\bibitem{von2007tutorial}
U.~Von~Luxburg, ``A tutorial on spectral clustering,'' \emph{Statistics and
  computing}, vol.~17, no.~4, pp. 395--416, 2007.

\bibitem{higham2002computing}
N.~J. Higham, ``Computing the nearest correlation matrix---a problem from
  finance,'' \emph{IMA journal of Numerical Analysis}, vol.~22, no.~3, pp.
  329--343, 2002.

\bibitem{kabsch1976solution}
W.~Kabsch, ``A solution for the best rotation to relate two sets of vectors,''
  \emph{Foundations of Crystallography}, vol.~32, no.~5, pp. 922--923, 1976.

\bibitem{pont20172017}
J.~Pont-Tuset, F.~Perazzi, S.~Caelles, P.~Arbel{\'a}ez, A.~Sorkine-Hornung, and
  L.~Van~Gool, ``The 2017 {DAVIS} challenge on video object segmentation,''
  \emph{arXiv preprint arXiv:1704.00675}, 2017.

\end{thebibliography}

\clearpage
\section*{Supplementary Material}
\appendix

\section{Preliminaries: Rigid Motion}
\label{sec:supp_prelim}

Every part of the KPS moves as a rigid body (\cref{sec:problem}), so we briefly review rigid transformations, the spectral clustering that groups points moving together, the estimation of their motion and the parameterization of rotations.

\paragraph{Rigid transformations.}
A rigid transformation $\mathbf T=(\mathbf R,\mathbf t)\in\mathrm{SE}(3)$ maps a point $\mathbf X$ to $\mathbf R\mathbf X+\mathbf t$, where $\mathbf R\in\mathrm{SO}(3)$ is a rotation, i.e., $\mathbf R^\top\mathbf R=\mathbf I$ with $\det\mathbf R=1$, and $\mathbf t\in\mathbb R^3$ is a translation.
It preserves the distance between any two points, which is the property tested by our part discovery (\cref{sec:init}).
Rotating about a center $\mathbf c$ rather than the origin, with $\mathbf t$ now the displacement of $\mathbf c$, gives
\begin{equation}
\mathbf X\mapsto\mathbf R(\mathbf X-\mathbf c)+\mathbf c+\mathbf t,
\label{eq:supp_center}
\end{equation}
which is how each part moves its member points about its canonical center $\bar{\boldsymbol\mu}_k$: the trajectory $\mathbf T_k(t)=(\mathbf R_k(t),\mathbf t_k(t))$ of \cref{sec:problem} takes this form with $\mathbf c=\bar{\boldsymbol\mu}_k$.

\paragraph{Spectral clustering.}
Spectral clustering~\cite{von2007tutorial} groups $N$ points from a symmetric affinity matrix $\mathbf Z\in\mathbb R^{N\times N}$, with $Z_{ij}$ near one when points $i$ and $j$ belong to the same group and near zero otherwise.
If $\mathbf Z$ is positive semidefinite with a unit diagonal, its eigendecomposition $\mathbf Z=\sum_m\lambda_m\mathbf u_m\mathbf u_m^\top$, with $\lambda_1\ge\lambda_2\ge\dots\ge0$, yields the factorization
\begin{equation}
\mathbf Z\approx\mathbf U\mathbf U^\top,\quad\mathbf U=\big[\sqrt{\lambda_1}\,\mathbf u_1,\dots,\sqrt{\lambda_{K_o}}\,\mathbf u_{K_o}\big],
\label{eq:supp_spectral}
\end{equation}
so the rows of $\mathbf U$ embed the points such that their inner products reproduce the affinities.
For $K_o$ ideal groups, with unit affinity inside a group and none across groups, $\mathbf Z$ is block diagonal: its nonzero eigenvalues are the $K_o$ group sizes, while the normalized rows of each group coincide, so $K_o$-means on these rows recovers the groups.
Because the unit diagonal fixes $\sum_m\lambda_m=\operatorname{tr}\mathbf Z=N$, counting the eigenvalues above $\alpha N$ keeps the groups with more than a fraction $\alpha$ of the points, which is how \cref{alg:parts} sets $K_o$.
An affinity estimated from noisy tracks may be indefinite, so \cref{alg:parts} first replaces it with the nearest positive semidefinite matrix with a unit diagonal~\cite{higham2002computing}.

\paragraph{Kabsch alignment.}
Given corresponding points $\{\mathbf Y_i\}$ and $\{\mathbf X_i\}$ with weights $\omega_i\ge0$, the rigid transformation that best aligns them in the weighted least-squares sense,
\begin{equation}
(\mathbf R^*,\mathbf t^*)=\operatorname*{arg\,min}_{\mathbf R\in\mathrm{SO}(3),\,\mathbf t\in\mathbb R^3}\;\sum_i\omega_i\big\|\mathbf R\mathbf Y_i+\mathbf t-\mathbf X_i\big\|_2^2,
\label{eq:supp_kabsch}
\end{equation}
has a closed-form solution~\cite{kabsch1976solution}.
Let $\bar{\mathbf Y}$ and $\bar{\mathbf X}$ be the weighted centroids, and let $\mathbf F\mathbf S\mathbf V^\top$ be the singular value decomposition of $\sum_i\omega_i(\mathbf Y_i-\bar{\mathbf Y})(\mathbf X_i-\bar{\mathbf X})^\top$.
The optimal rotation is then $\mathbf R^*=\mathbf V\operatorname{diag}\big(1,1,\det(\mathbf V\mathbf F^\top)\big)\mathbf F^\top$, whose last diagonal entry excludes reflections, with the translation $\mathbf t^*=\bar{\mathbf X}-\mathbf R^*\bar{\mathbf Y}$.
This translation is taken about the origin, so for a part the displacement $\mathbf t_k$ of its center is $\mathbf R^*\bar{\boldsymbol\mu}_k+\mathbf t^*-\bar{\boldsymbol\mu}_k$.
In our pipeline, the weights reflect the visibility and tracking uncertainty of each point.
A robust variant further down-weights points with large residuals.

\paragraph{Unit quaternions.}
A rotation can also be written as a unit quaternion $\mathbf q\in\mathbb R^4$ with $\|\mathbf q\|_2=1$, where $\mathbf q_0=(1,0,0,0)$ is the identity, while $\mathbf q$ and $-\mathbf q$ give the same rotation.
Since every nonzero four-vector becomes a unit quaternion after normalization, a rotation trajectory can be modeled as an unconstrained offset added to $\mathbf q_0$ and normalized afterwards.

\section{Model and Implementation Details}
\label{sec:supp_impl}

\subsection{Part Discovery and Trajectory Fitting}
\label{sec:supp_kps}

In \cref{alg:parts}, the noise model $\sigma_i(t)$ is bounded below by $\epsilon_\sigma=10^{-6}$, and the affinity is built on the $N=512$ tracks selected by farthest-point sampling.
Two tracks count as co-visible only when both are visible in at least $\tau_v=12$ common frames whose first and last lie at least 24 frames apart; otherwise their affinity is zero.
The part count is set with $\alpha=0.03$, whose sensitivity is analyzed in \cref{sec:supp_sensitivity}.
The coefficients in \cref{eq:basis} are optimized with Adam~\cite{kingma2014adam}.

\subsection{Control Maps and Conditioning}
\label{sec:supp_render}

The renderer $\mathcal R$ in \cref{eq:task} produces pixel-aligned control maps at the target resolution, encoding RGB, depth, and mask information, as illustrated in \cref{fig:overview}.

\begin{table}[t]
  \caption{\textbf{Model configuration.}
  We list the architecture of the generator, its inputs, and the training and inference settings.}
  \label{tab:config}
  \centering
  \small
  \begin{tabular}{ll}
    \toprule
    \textbf{Setting} & \textbf{Value} \\
    \midrule
    Pre-trained backbone & Wan2.1-T2V-14B \\
    Text encoder & umT5-XXL \\
    VAE compression ($T\times H\times W$) & $4\times8\times8$ \\
    Patch size ($T\times H\times W$) & $1\times2\times2$ \\
    Hidden dimension & 5120 \\
    FFN dimension & 13824 \\
    \# DiT layers & 40 \\
    \# Attention heads & 40 \\
    Adapter injection blocks & 8 blocks \\
    Parameters (total / trainable) & 17.34B / 3.05B \\
    \midrule
    Frames & 81 \\
    Resolution & $480\times832$ \\
    Control maps & RGB, depth, mask \\
    \midrule
    Optimizer & AdamW \\
    Learning rate & $2\times10^{-5}$ \\
    Warm-up steps & 250 \\
    Batch size & 16 \\
    Text dropout & 0.1 \\
    GPUs & 16 $\times$ H200 \\
    \midrule
    Sampler & UniPC (shift 16) \\
    Sampling steps & 30 \\
    Guidance scale & 5.0 \\
    TeaCache~\cite{liu2025timestep} threshold & 0.10 \\
    \bottomrule
  \end{tabular}
\end{table}

\paragraph{Joint rendering and occlusion.}
The background point cloud $\mathcal P$ is rasterized as small disks of a fixed radius, and each part ellipsoid as a closed surface with the semi-axes of \cref{sec:problem}.
Both are written into one z-buffer, which gives the depth map and the visibility mask: a part in front of the background covers it, a part behind a background structure stays hidden, and pixels that neither reaches remain empty.
The depth map stores the nearest depth, normalized with one depth range per clip.
The RGB map instead composites the visible parts over the background: a background pixel takes the color of its point, and each part is drawn as the projection of its ellipsoid, a 2D Gaussian whose density, divided by its maximum, serves as opacity.
Overlapping parts are blended from back to front, ordered per pixel by the depth at which the ray enters each ellipsoid.

\paragraph{Axis colors.}
The color of a part pixel is computed at the point $\mathbf Y$ where the pixel ray enters the ellipsoid.
This point is moved back to the first-frame pose of the part and expressed in its principal axes there, $\mathbf c=\operatorname{diag}(\boldsymbol\lambda_k)^{-1/2}\mathbf U_k^\top(\mathbf Y-\bar{\boldsymbol\mu}_k)$, with the columns of $\mathbf U_k$ ordered from the longest axis to the shortest.
The pixel then takes the color $0.5+0.5\,\mathbf c/\|\mathbf c\|_2$.
Since eigenvectors are defined only up to sign, the signs are fixed once per part in the first-frame camera: the shortest axis points toward the camera, the longest axis points down the image, and the middle axis completes a right-handed frame.
Nearly spherical parts, whose axes are ill-defined, use the axes of the first-frame camera instead (\cref{sec:init}).
The colors thus depend only on the first-frame geometry of each part, and all parts share one palette, so the visible colors change only when a part turns relative to the camera.

\paragraph{Mask and injection.}
The visibility mask is determined by depth-tested foreground occupancy, distinguishing dynamic parts from the static background at each frame.
Both RGB and depth sequences are encoded using the frozen VAE, and their latent representations are concatenated along the channel dimension.
To preserve explicit visibility information, the mask is incorporated without VAE encoding.
Specifically, non-overlapping $8\times8$ spatial blocks are rearranged into 64 channels at the latent resolution, with temporal alignment achieved through nearest-neighbor resampling.
The resulting mask features are concatenated with the RGB and depth latents and projected into tokens via the adapter's patch embedding.
These tokens are processed by trainable adapter blocks operating in parallel with the frozen backbone, whose intermediate features are injected into selected backbone blocks through zero-initialized projections (\cref{tab:config}).

\subsection{Single-image Inference}
\label{sec:supp_single}

\begin{figure}[t]
  \centering
  \includegraphics[width=\linewidth]{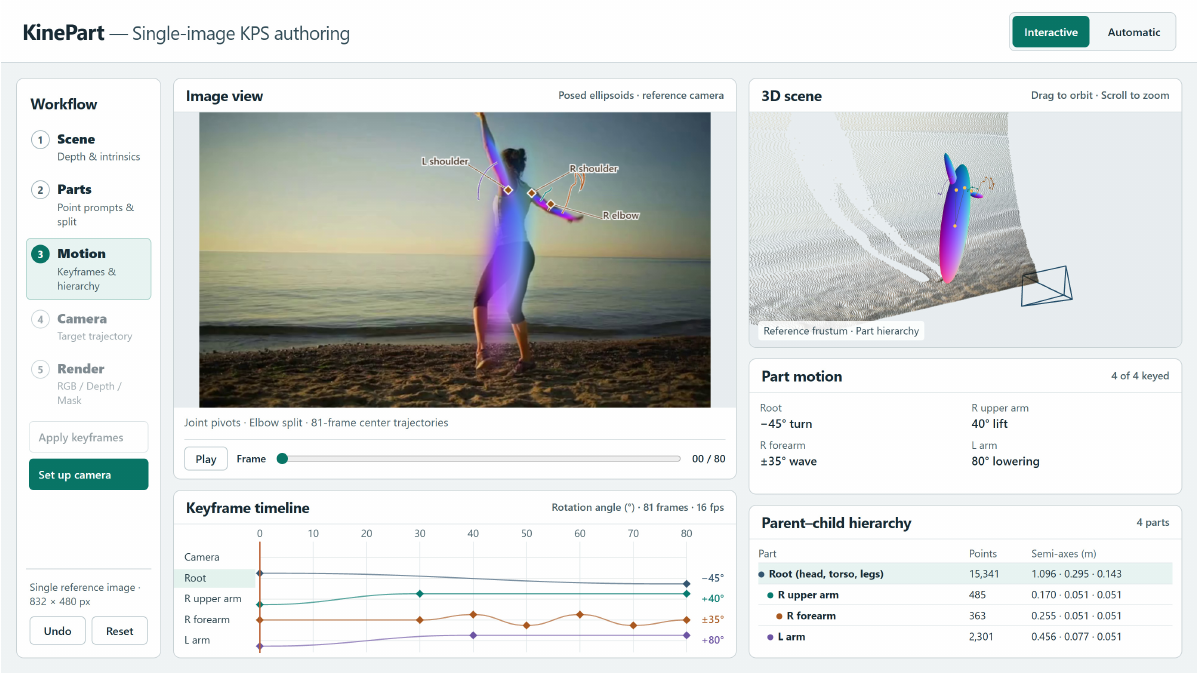}
  \caption{\textbf{Interactive single-image KPS authoring.}
  Starting from a single reference image, the five-step workflow (left) lifts the scene into 3D, segments animated parts and joint pivots via point prompts (splitting the right upper arm and forearm at the elbow while merging unedited regions into the root part), organizes parts into a parent--child hierarchy (bottom right), and interpolates keyframed $\mathrm{SE}(3)$ motions (bottom left) into smooth 81-frame 3D trajectories (top right).
  The top-right mode toggle switches between interactive authoring and automatic preview-and-edit authoring.}
  \label{fig:single_image}
\end{figure}

KinePart supports two category-agnostic workflows for obtaining a Kinematic Part State $\mathcal S$ from a single reference image $I$ alone, without requiring category templates or retraining.

\paragraph{Interactive part authoring.}
We first estimate metric depth with camera intrinsics from $I$, segment foreground subjects via SAM~2~\cite{ravi2025sam}, and lift all background pixels outside the object masks into the static background point cloud $\mathcal P$.
To specify articulated parts, the user selects only the regions to be animated via point prompts in SAM~2, optionally splitting continuous regions (such as an upper arm and forearm within one sleeve) at a user-clicked joint pivot, while all unedited regions of the object automatically merge into a single root part.
Each selected region is lifted to 3D and fitted with the exact same canonical ellipsoid formulation, 90th-percentile Mahalanobis scale, and principal-axis color coding as in \cref{sec:init,sec:supp_render}.
The user then prescribes keyframed $\mathrm{SE}(3)$ poses for the animated parts together with a target camera trajectory, optionally linking the parts in a parent--child hierarchy so that distal parts inherit the motion of their parents.
The continuous-time model (\cref{sec:motion}) then turns these keyframes into smooth part trajectories, from which the pixel-aligned RGB, depth, and mask control maps are rendered.
As illustrated in \cref{fig:single_image}, the authoring interface exposes this five-step pipeline alongside a live 3D scene view, a parent--child hierarchy panel, and an 81-frame keyframe timeline, with a top-right toggle to switch to the preview-and-edit mode below.

\paragraph{Preview-and-edit authoring.}
For complex full-body dynamics such as walking or dancing that are tedious to keyframe manually, an off-the-shelf image-to-video generator~\cite{wan2025wan} can first synthesize a rough preview clip from $I$ and the text prompt $c$.
Running our standard video pipeline (\cref{sec:init,sec:motion}) on this preview automatically discovers its parts and continuous trajectories directly anchored to the reference frame $I$, without requiring cross-subject retargeting.
The user can then apply any training-free part-level edit, such as freezing, amplifying, retiming, or swapping part motions, and can also prescribe a new camera trajectory before regenerating the final video from $I$.

\subsection{Model Configuration}
\label{sec:supp_config}

\cref{tab:config} summarizes our generator configuration, where each trainable KPS adapter block mirrors a Wan2.1-T2V-14B~\cite{wan2025wan} DiT layer and attaches at uniform five-layer intervals so that training starts from the unmodified pre-trained prior.
The parameter counts in \cref{tab:config} cover the diffusion model and the adapter, excluding the text encoder and the VAE.
During training on KineParts-106K, we keep the diffusion backbone, text encoder, and VAE frozen, optimizing only the adapter under the latent flow-matching objective with \texttt{bfloat16} mixed precision and gradient checkpointing.
The learning rate follows a linear warm-up schedule, while random text-prompt dropout enables classifier-free guidance at inference.
All ablation variants in \cref{sec:ablation} are trained with this configuration on the same KineParts-106K training set.
With the data and backbone fixed, the Single Gaussian variant still has a 91.7\% higher EPE than ours (23.06 vs.\ 12.03, \cref{tab:ablation}), so this gap stems from the parts rather than from the scale of the training data.
For sampling, we enable TeaCache~\cite{liu2025timestep} after the first five denoising steps to preserve the global scene layout and motion before accelerating inference; the resulting runtime and memory profile are detailed in \cref{sec:inference}.

\section{Inference Efficiency}
\label{sec:inference}

\begin{table}[t]
  \caption{\textbf{Runtime of our pipeline.}
  We report the wall-clock time of each stage for one 81-frame clip.
  A check mark indicates a stage run once per source video.}
  \label{tab:runtime}
  \centering
  \small
  \setlength{\tabcolsep}{10pt}
  \begin{tabular}{lcc}
    \toprule
    \textbf{Stage} & \textbf{Time (s)} & \textbf{Once per video} \\
    \midrule
    Depth and camera (MegaSaM~\cite{li2025megasam}) & 194.0 & \checkmark \\
    Object masks (Grounded-SAM2~\cite{liu2024grounding,ravi2025sam}) & 27.5 & \checkmark \\
    3D point tracking (TAPIP3D~\cite{zhang2026tapip3d}) & 71.4 & \checkmark \\
    Part discovery (\cref{sec:init}) & 24.0 & \checkmark \\
    Trajectory fitting (\cref{sec:motion}) & 177.0 & \checkmark \\
    \midrule
    Control map rendering (\cref{sec:gen}) & 73.9 & $\times$ \\
    Video generation (\cref{sec:gen}) & 317.4 & $\times$ \\
    \bottomrule
  \end{tabular}
\end{table}

We time our pipeline on a single H200 GPU.
All times are wall-clock seconds for one clip, excluding model loading, and the peak memory is the maximum GPU memory used during generation.
With 30 sampling steps and TeaCache, our model generates an 81-frame clip at $480\times832$ in about 317 seconds, from the prepared inputs to the decoded frames, with a peak memory of about 91 GB.

\cref{tab:runtime} breaks down the time to recover the KPS of a clip, render its control maps and generate a video.
The KPS of a source video is recovered only once, and each edit changes only the part trajectories, so it requires only rendering and generation.

\section{Dataset Details}
\label{sec:supp_data}

\paragraph{Source videos.}
KineParts-106K draws on three public video datasets, whose statistics and splits are summarized in \cref{tab:data}.
RealCOD~\cite{zhang2026symphomotion} collects web videos with both camera and object motion, describing every moving object in text.
Sekai-Real-HQ~\cite{li2026sekai} consists of one-minute first-person videos of walks through cities, while SpatialVID-HQ~\cite{wang2026spatialvid} covers in-the-wild scenes recorded under diverse camera motion.

\paragraph{Clip selection.}
Every clip spans 81 frames: RealCOD clips already have this length, whereas each Sekai-Real-HQ or SpatialVID-HQ video contributes at most one 81-frame window.
In RealCOD, Grounded-SAM2~\cite{liu2024grounding,ravi2025sam} segments the subjects of the first frame, and a clip is kept when these masks cover the moving objects described by the dataset.
Since Sekai-Real-HQ and SpatialVID-HQ carry no object labels, we retain only the windows whose first frame shows a few prominent subjects, none of them tiny, truncated by the image border or heavily occluded.
Tiny subjects yield too few tracks to separate their parts, while truncated or occluded ones leave some parts unobserved.

\paragraph{KPS annotation.}
We recover the KPS of each selected clip as described in \cref{sec:init,sec:motion}.
MegaSaM~\cite{li2025megasam} estimates per-frame depth and camera poses, Grounded-SAM2 propagates the object masks through the clip, and TAPIP3D~\cite{zhang2026tapip3d} tracks points on every object in 3D.
Part discovery groups these tracks into rigid parts, whose continuous trajectories are then fitted over all frames.
Each clip also receives a caption from Qwen2.5-VL-72B~\cite{bai2025qwen25vltechnicalreport} following the Cosmos-3 protocol~\cite{agarwal2026cosmos}.
To keep only reliable annotations, we accept a clip when the fitted trajectories of all its objects agree with their per-frame observations and the rendered parts stay aligned with the object masks throughout the clip.

\begin{table}[t]
  \caption{\textbf{Summary and splits of KineParts-106K.}
  We report the curated training/test splits of each source and the unified specifications and structured annotations shared across all clips.}
  \label{tab:data}
  \centering
  \small
  \setlength{\tabcolsep}{8pt}
  \begin{tabular}{lccc}
    \toprule
    \textbf{Statistic} & \textbf{RealCOD} & \textbf{Sekai-Real-HQ} & \textbf{SpatialVID-HQ} \\
    \midrule
    \multicolumn{4}{l}{\textit{Source and Split Statistics}} \\
    Train clips & 19,879 & 17,785 & 68,263 \\
    Train share & 19\% & 17\% & 64\% \\
    Test clips & 200 & 200 & 200 \\
    Curated clips & 20,079 & 17,985 & 68,463 \\
    \midrule
    \multicolumn{4}{l}{\textit{Unified Specifications and Annotations}} \\
    Frame resolution & \multicolumn{3}{c}{$480\times832$} \\
    Frames per clip & \multicolumn{3}{c}{81} \\
    Frame rate & \multicolumn{3}{c}{16 FPS} \\
    Total duration & \multicolumn{3}{c}{$\sim$150 hours} \\
    Scene coverage & \multicolumn{3}{c}{Web dynamic / urban walking / in-the-wild} \\
    Subject categories & \multicolumn{3}{c}{Humans, animals, vehicles} \\
    Camera motion & \multicolumn{3}{c}{Unconstrained 6-DoF monocular} \\
    Structured annotations & \multicolumn{3}{c}{KPS (bg.\ cloud \& part trajs), camera, caption} \\
    Test split protocol & \multicolumn{3}{c}{300 high-articulation + 300 random} \\
    \bottomrule
  \end{tabular}
\end{table}

\paragraph{Splits.}
KineParts-106K contains 105,927 training clips and 600 test clips.
About 19\% of the training clips come from RealCOD, 17\% from Sekai-Real-HQ and 64\% from SpatialVID-HQ.
The test set takes 200 clips from each source, chosen from the recovered masks, tracks and camera poses alone before any method is run on them.
We require the largest object to occupy at least 3\% of the first frame.
To favor strong articulation, we fit a single rigid motion to all tracks of each object, without using our parts, and score a clip by the largest fitting residual among its objects, normalized by the object size.
Half of the test clips are drawn uniformly from the top third of the candidates by this score, the other half at random from the rest, with at most one clip per source video.

\section{Evaluation Protocol}
\label{sec:supp_eval}
Object masks of each generated video are segmented with Grounded-SAM2~\cite{liu2024grounding,ravi2025sam}.
Points are tracked from the first frame with CoTracker3~\cite{karaev2025cotracker3} in both the generated and the ground-truth videos, rather than with TAPIP3D, so that motion is not measured by the tracker that produced our training data.
These points are held out: before constructing any method's control, including our part discovery and ellipsoid fitting, we randomly reserve 20\% of the tracks of each object that are visible in the first frame for evaluation.
Unless stated otherwise, each metric is computed per clip and then averaged over clips.
Pixel distances are measured at $480\times832$, rotations in radians, and 3D distances in the reconstructed scene scale of each video, while IoU and accuracy scores are percentages.

The Overall Score of VBench-I2V~\cite{huang2024vbench,huang2025vbench++} averages the eight dimension scores in \cref{tab:quality}.
FID~\cite{heusel2017gans} compares 16 frames sampled uniformly from each generated clip with the same frames of the ground-truth clips, and FVD~\cite{unterthiner2018towards} compares I3D features of all 81 frames; both are computed once over all test clips.

Let $\mathbf R^t$ and $\mathbf c^t$ be the rotation and center of the camera at frame $t$ relative to the first frame, estimated from the generated video (gen) or taken from the ground truth (gt).
RotErr and TransErr~\cite{he2024cameractrl} sum the errors over the 81 frames,
\begin{equation}
\begin{aligned}
\mathrm{RotErr}&=\sum_{t}\arccos\frac{\operatorname{tr}\big(\mathbf R^t_{\mathrm{gen}}{\mathbf R^{t}_{\mathrm{gt}}}^{\top}\big)-1}{2},\\
\mathrm{TransErr}&=\sum_{t}\big\|\mathbf c^t_{\mathrm{gen}}-\mathbf c^t_{\mathrm{gt}}\big\|_2.
\end{aligned}
\label{eq:supp_camera}
\end{equation}

ObjMC~\cite{wang2024motionctrl} follows the center $\mathbf m^t$ of each object, the mean of the 3D points inside its mask at frame $t$.
A ground-truth object $o$ and a generated object $k$ are compared over the frames $\mathcal T_{ok}$ where both centers exist,
\begin{equation}
d(o,k)=\frac{1}{|\mathcal T_{ok}|}\sum_{t\in\mathcal T_{ok}}\big\|\mathbf m^t_k-\mathbf m^t_o\big\|_2,
\label{eq:supp_objmc}
\end{equation}
and the Hungarian algorithm on these distances matches the objects one to one.
ObjMC averages $d(o,k)$ over all ground-truth objects of the test set, counting an unmatched object as 10.
The other metrics use the held-out points.
Let $\mathcal V$ be the point--frame pairs $(i,t)$ visible in the ground truth after the first frame, $\mathbf p_i^t$ and $\hat{\mathbf p}_i^t$ the ground-truth and tracked pixel positions of point $i$, and $\mathbf X_i^t$ and $\hat{\mathbf X}_i^t$ these points lifted to 3D with the depth recovered from each video, so that
\begin{equation}
\begin{aligned}
\mathrm{EPE}&=\frac{1}{|\mathcal V|}\sum_{(i,t)\in\mathcal V}\big\|\hat{\mathbf p}_i^t-\mathbf p_i^t\big\|_2,\\
\mathrm{PA\text{-}EPE}&=\frac{1}{|\mathcal V|}\sum_{(i,t)\in\mathcal V}\big\|\mathcal A^t_{o(i)}\big(\hat{\mathbf X}_i^t\big)-\mathbf X_i^t\big\|_2,
\end{aligned}
\label{eq:supp_epe}
\end{equation}
where $\mathcal A^t_o$ is the similarity transform that best aligns the tracked points of object $o$ to their ground truth at frame $t$, as PA-MPJPE does for body joints, so PA-EPE measures how the parts move relative to their object.
IG-IoU~\cite{cao20264director} evaluates the first ground-truth object on 16 frames $t_1,\dots,t_{16}$ sampled uniformly from those where it is visible,
\begin{equation}
\mathrm{IG\text{-}IoU}=\frac{100}{16}\sum_{j=1}^{16}g_j\,\mathrm{IoU}\big(\hat M^{t_j},M^{t_j}\big),
\label{eq:supp_igiou}
\end{equation}
where $M$ is its mask, $\hat M$ the mask of the generated object that overlaps it most in the first frame, and the gate $g_j\in\{0,1\}$ is zero when Qwen3.8-27B~\cite{qwen38_27b} judges that the object has lost its identity.

The control signals in \cref{tab:signal} are instead evaluated before generation, by moving the same points with the control of each method and comparing them with their ground truth.
Here $\hat{\mathbf p}_i^t$ and $\hat{\mathbf X}_i^t$ are the positions given by the control: 2D EPE follows \cref{eq:supp_epe}, and 3D EPE takes the 3D distance in camera coordinates instead.
The accuracy scores average, over the thresholds $\Delta=\{1,2,4,8,16\}$ pixels, the percentage of points within each threshold,
\begin{equation}
{<}\delta^{x}_{\mathrm{avg}}=\frac{100}{|\Delta|}\sum_{\delta\in\Delta}\frac{1}{|\mathcal V|}\sum_{(i,t)\in\mathcal V}\mathbf 1\big[\|\hat{\mathbf p}_i^t-\mathbf p_i^t\|_2<\delta\big],
\label{eq:supp_delta}
\end{equation}
with positions rescaled to $256\times256$ as in TAP-Vid~\cite{doersch2022tap}.
APD$_{\mathrm{3D}}$~\cite{koppula2024tapvid} applies the same rule to the 3D error, turning each threshold into the radius $\delta z_i^t/f$ with the ground-truth depth $z_i^t$ and the focal length $f$.

\section{Additional Experiments and Analysis}
\label{sec:supp_exp}

\subsection{Zero-shot Generalization on DAVIS}
\label{sec:supp_davis}

\begin{table}[t]
  \caption{\textbf{Zero-shot generalization on DAVIS 2017.}
  We report the VBench-I2V Overall Score and the camera and object motion metrics on DAVIS 2017 clips.}
  \label{tab:davis}
  \centering
  \small
  \setlength{\tabcolsep}{8pt}
  \begin{tabular}{lcccccc}
    \toprule
    \textbf{Method} & \begin{tabular}[c]{@{}c@{}}\textbf{Overall}\\\textbf{Score}$\uparrow$\end{tabular}
    & \textbf{RotErr}$\downarrow$ & \textbf{TransErr}$\downarrow$ & \textbf{ObjMC}$\downarrow$
    & \textbf{EPE}$\downarrow$ & \textbf{PA-EPE}$\downarrow$ \\
    \midrule
    \textbf{PaC}~\cite{chen2025perception} & 81.08 & 8.586 & 11.283 & 0.445 & 97.71 & 0.018 \\
    \textbf{VerseCrafter}~\cite{zheng2026versecrafter} & 83.68 & 6.492 & 7.936 & 0.497 & 60.43 & 0.014 \\
    \textbf{SymphoMotion}~\cite{zhang2026symphomotion} & 83.48 & 4.069 & 5.308 & 0.684 & 68.32 & 0.015 \\
    \textbf{GWTT}~\cite{namekata2026go} & 83.06 & 4.759 & 6.503 & 0.728 & 25.40 & \textbf{0.013} \\
    \textbf{4Director}~\cite{cao20264director} & 83.72 & 4.034 & 3.993 & 0.483 & 61.37 & 0.016 \\
    \textbf{GenCine}~\cite{zhang2026generative} & 82.03 & 5.562 & 8.027 & 0.701 & 93.12 & 0.016 \\
    \midrule
    \rowcolor{OursBlue}
    \textbf{Ours} & \textbf{83.96} & \textbf{4.012} & \textbf{3.476} & \textbf{0.417} & \textbf{23.63} & \textbf{0.013} \\
    \bottomrule
  \end{tabular}
\end{table}

To test generalization beyond KineParts-106K, we evaluate all methods zero-shot on DAVIS 2017~\cite{pont20172017}, whose videos are not part of our training data.
Because most DAVIS 2017 sequences are shorter than 81 frames, we pad shorter clips by repeating their last frame and compute all metrics on the original frames only.
We randomly select 30 clips in proportion to the official split (20 from the training set and 10 from the validation set).
As shown in \cref{tab:davis}, KinePart achieves the best performance across all metrics.

\subsection{Part-level Editing}
\label{sec:supp_editing}

\begin{table}[t]
  \caption{\textbf{Part-level editing.}
  We report the EPE of the edited part under each type of edit and of the other parts, together with VBench-I2V scores for subject consistency, background consistency and imaging quality.}
  \label{tab:editing}
  \centering
  \small
  \setlength{\tabcolsep}{5pt}
  \begin{tabular}{lccccccc}
    \toprule
    \textbf{Method} & \begin{tabular}[c]{@{}c@{}}\textbf{Freeze}\\\textbf{EPE}$\downarrow$\end{tabular}
    & \begin{tabular}[c]{@{}c@{}}\textbf{Amplify}\\\textbf{EPE}$\downarrow$\end{tabular}
    & \begin{tabular}[c]{@{}c@{}}\textbf{Retime}\\\textbf{EPE}$\downarrow$\end{tabular}
    & \begin{tabular}[c]{@{}c@{}}\textbf{Other parts}\\\textbf{EPE}$\downarrow$\end{tabular}
    & \begin{tabular}[c]{@{}c@{}}\textbf{Subject}\\\textbf{Consistency}$\uparrow$\end{tabular}
    & \begin{tabular}[c]{@{}c@{}}\textbf{Background}\\\textbf{Consistency}$\uparrow$\end{tabular}
    & \begin{tabular}[c]{@{}c@{}}\textbf{Imaging}\\\textbf{Quality}$\uparrow$\end{tabular} \\
    \midrule
    \textbf{PaC}~\cite{chen2025perception} & 35.56 & 46.90 & 38.36 & 24.75 & 90.96 & 88.99 & 67.41 \\
    \textbf{GWTT}~\cite{namekata2026go} & 36.45 & 26.48 & 30.43 & 9.43 & 93.31 & 92.12 & 71.17 \\
    \textbf{GenCine}~\cite{zhang2026generative} & 28.08 & 32.01 & 30.76 & 16.17 & 91.48 & 92.00 & 69.55 \\
    \midrule
    \rowcolor{OursBlue}
    \textbf{Ours} & \textbf{20.21} & \textbf{23.37} & \textbf{19.57} & \textbf{9.40} & \textbf{93.34} & \textbf{92.64} & \textbf{71.85} \\
    \bottomrule
  \end{tabular}
\end{table}

Because counterfactual part edits lack real ground-truth videos, \cref{tab:editing} evaluates adherence to prescribed target trajectories alongside preservation of unedited parts and visual quality.
For each object, we designate the part with the most member tracks as the root and edit the rigid transformation of the part moving most relative to it, keeping all other parts, the camera, and the first frame fixed.
Specifically, \emph{Freeze} holds the first-frame relative pose, \emph{Amplify} scales relative rotation and translation by $1.5\times$, and \emph{Retime} delays the relative motion by 20 frames while holding the initial relative pose.
Across all methods, we remove caption clauses describing the edited part's original action, evaluating EPE against the edited target trajectory for the modified part and the original trajectories for the remaining parts.
We compare only baselines supporting local or point-level control, converting the same edited 3D part motion into unit spheres for Perception-as-Control, part-level tracks with background tracks for Go-with-the-Track, and one local handle per part for GenCine; the discovered parts thus serve solely as a shared edit specification rather than an input advantage unique to KinePart.
As shown in \cref{tab:editing}, KinePart achieves the lowest error on the edited part across all three edits without disturbing unedited parts, while maintaining the highest consistency and imaging quality.

\subsection{User Study}
\label{sec:supp_user}

\begin{table}[t]
  \caption{\textbf{User study.}
  We report mean human ratings on a 1--5 scale (higher is better) for motion adherence and visual quality on reconstructed videos, and additionally preservation of unedited content on edited videos.
  For the identity gate of IG-IoU, we report the agreement (\%) between Qwen3.8-27B and the human majority vote on frames sampled from each method.}
  \label{tab:user}
  \centering
  \small
  \setlength{\tabcolsep}{8pt}
  \begin{tabular}{lcccccc}
    \toprule
    \multirow{2}{*}[-2pt]{\textbf{Method}} & \multicolumn{2}{c}{\textbf{Reconstruction}} & \multicolumn{3}{c}{\textbf{Editing}} & \textbf{Identity gate} \\
    \cmidrule(lr){2-3}\cmidrule(lr){4-6}\cmidrule(lr){7-7}
    & \textbf{Motion}$\uparrow$ & \textbf{Quality}$\uparrow$ & \textbf{Motion}$\uparrow$ & \textbf{Unedited}$\uparrow$ & \textbf{Quality}$\uparrow$ & \textbf{Agreement}$\uparrow$ \\
    \midrule
    \textbf{PaC}~\cite{chen2025perception} & 2.98 & 2.76 & 2.64 & 2.87 & 2.69 & 83.3 \\
    \textbf{GWTT}~\cite{namekata2026go} & 3.87 & 3.92 & 3.54 & 3.76 & 3.81 & 86.7 \\
    \textbf{GenCine}~\cite{zhang2026generative} & 3.64 & 3.45 & 3.03 & 3.27 & 3.22 & 85.0 \\
    \midrule
    \rowcolor{OursBlue}
    \textbf{Ours} & \textbf{4.34} & \textbf{4.29} & \textbf{4.01} & \textbf{3.94} & \textbf{4.16} & \textbf{88.3} \\
    \bottomrule
  \end{tabular}
\end{table}

We further conduct a user study with 15 participants evaluating the fine-grained control methods on 30 reconstructed and 30 edited videos presented in randomized, anonymized order (\cref{tab:user}).
Participants score each video on a 1--5 scale for motion adherence and visual quality, with an additional score for preserving unedited content on edited videos.
To validate the identity gate of IG-IoU (\cref{sec:supp_eval}), participants also judge on 60 frames sampled per method whether the object evaluated by IG-IoU retains its identity, comparing the majority vote against Qwen3.8-27B.
KinePart achieves the highest mean ratings across all criteria on both reconstruction and part-level editing.
Qwen3.8-27B agrees with human judgments on 85.8\% of the sampled frames across all methods, confirming that IG-IoU aligns well with human perception of object identity.

\subsection{Sensitivity of Part Discovery}
\label{sec:supp_sensitivity}

\begin{table}[t]
  \caption{\textbf{Sensitivity of part discovery.}
  We sweep the eigenvalue threshold $\alpha$ in \cref{alg:parts} from $0.01$ to $0.05$, reporting the Mask IoU of the projected part ellipsoids, the 2D/3D EPE of the control signals, and the average number of discovered parts per object (Avg.\ $K_o$).}
  \label{tab:sensitivity}
  \centering
  \small
  \setlength{\tabcolsep}{10pt}
  \begin{tabular}{lcccc}
    \toprule
    $\boldsymbol{\alpha}$ & \textbf{Mask IoU}$\uparrow$ & \textbf{2D EPE}$\downarrow$ & \textbf{3D EPE}$\downarrow$ & \textbf{Avg.}$\,\boldsymbol{K_o}$ \\
    \midrule
    0.01 & 0.746 & 6.18 & 0.011 & 9.8 \\
    0.02 & 0.745 & 6.21 & 0.011 & 9.4 \\
    \rowcolor{OursBlue}
    0.03 (default) & 0.739 & 6.33 & 0.011 & 6.7 \\
    0.04 & 0.721 & 7.02 & 0.011 & 5.1 \\
    0.05 & 0.705 & 8.09 & 0.012 & 3.8 \\
    \bottomrule
  \end{tabular}
\end{table}

\cref{tab:sensitivity} examines the sensitivity of part discovery to the eigenvalue threshold $\alpha$ that determines the part count $K_o$ in \cref{alg:parts}.
We vary $\alpha$ from $0.01$ to $0.05$ around its default value of $0.03$ on clips, measuring Mask IoU between the rendered part ellipsoids and object masks alongside the 2D and 3D EPE of the control signals.
Lowering $\alpha$ from $0.03$ to $0.01$ inflates the average part count by 46.3\% through over-segmentation, while improving Mask IoU by only 0.9\%, reducing 2D EPE by 2.4\%, and leaving 3D EPE unchanged.
Conversely, raising $\alpha$ from $0.03$ to $0.05$ merges distinct moving parts into 43.3\% fewer clusters, which increases 2D EPE by 27.8\% and lowers Mask IoU by 4.6\%; even at this coarsest setting, however, the control signals remain 38.9\% lower in 2D EPE and 33.3\% lower in 3D EPE than the strongest baselines in \cref{tab:signal}.
The default threshold $\alpha=0.03$ therefore sits at the knee of the compactness--accuracy trade-off, delivering near-saturated tracking accuracy with compact, editable part counts.

\subsection{Interpolation through Occlusions}
\label{sec:supp_interp}

To test whether our continuous-time trajectories interpolate through occlusions, we remove every observation in the middle 15\% of the frames before discovering and fitting the parts, and all variants share these parts (\cref{tab:interp}).
The held-out points of \cref{sec:supp_eval} are then moved with each variant and compared with their ground truth on these frames only.
The per-frame variants fill the missing frames by interpolating between the nearest observed poses, whereas our trajectory is sampled at these times directly.
On the occluded frames, our continuous trajectories reduce 2D EPE by 37.5\% and 3D EPE by 48.1\% compared with the strongest per-frame baseline, while raising $<\!\delta^{x}_{\mathrm{avg}}$ by 10.8 points and APD$_{\mathrm{3D}}$ by 15.7 points.
Because the polynomial--Fourier basis fits global velocity and articulation trends across all visible frames rather than connecting only the two boundary poses, it bridges extended occlusions smoothly and maintains high tracking accuracy.

\begin{table}[t]
  \caption{\textbf{Interpolation through occlusions.}
  With the observations of the middle 15\% of the frames removed before the parts are discovered and fitted, we report the point tracking metrics on these frames.}
  \label{tab:interp}
  \centering
  \small
  \setlength{\tabcolsep}{10pt}
  \begin{tabular}{lcccc}
    \toprule
    \textbf{Variant} & \textbf{2D EPE}$\downarrow$ & $\boldsymbol{<\!\delta^{x}_{\mathrm{avg}}}\uparrow$
    & \textbf{3D EPE}$\downarrow$ & \textbf{APD}$_{\mathbf{3D}}\uparrow$ \\
    \midrule
    \textbf{Per-frame} & 14.00 & 59.75 & 0.029 & 23.07 \\
    \textbf{Per-frame + Gaussian filter} & 13.08 & 61.19 & 0.027 & 24.46 \\
    \midrule
    \rowcolor{OursBlue}
    \textbf{Ours} & \textbf{8.17} & \textbf{71.95} & \textbf{0.014} & \textbf{40.19} \\
    \bottomrule
  \end{tabular}
\end{table}

\section{Additional Qualitative Results}
\label{sec:supp_results}

\begin{figure}[!t]
  \centering
  \includegraphics[width=\linewidth]{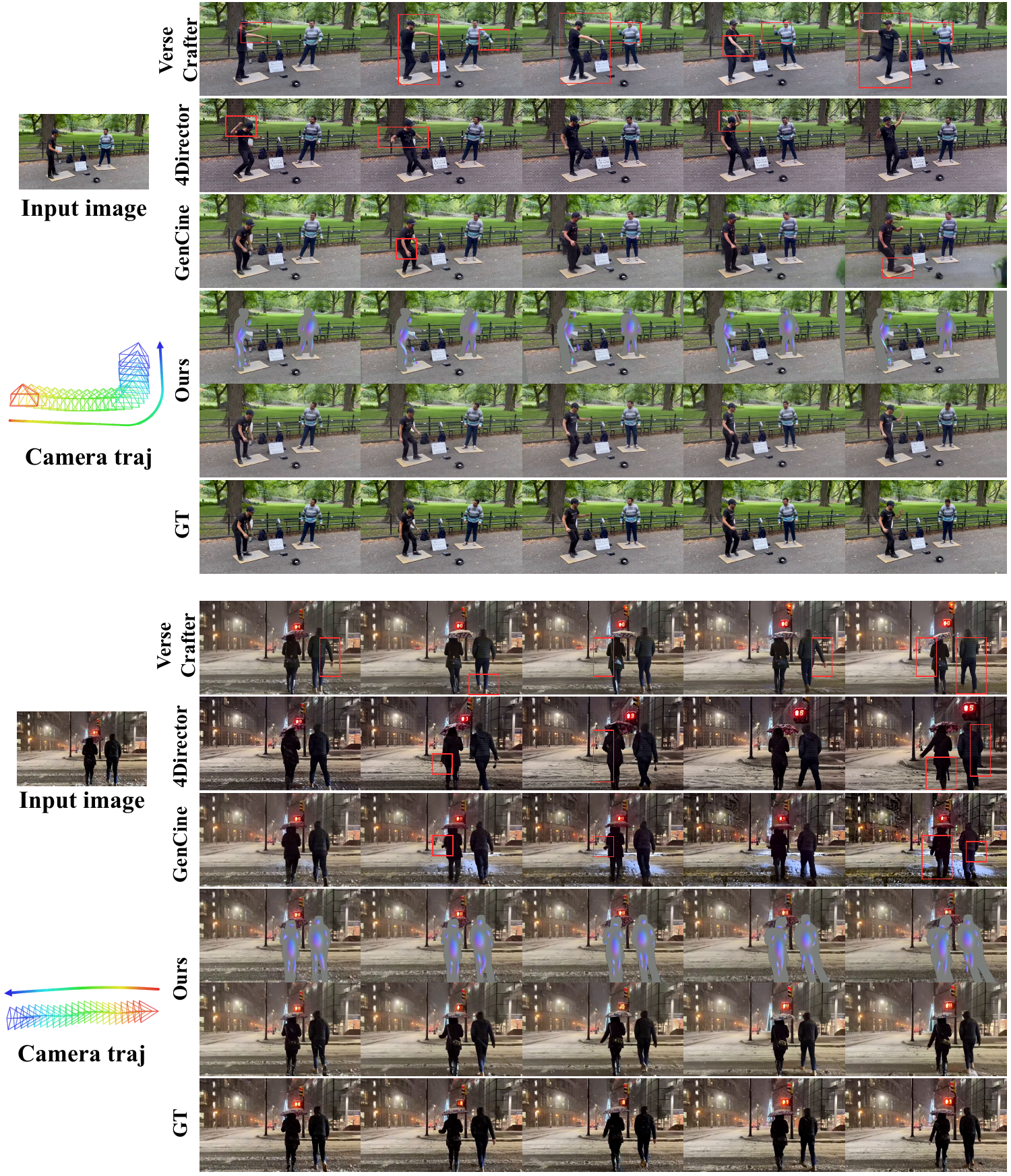}
  \caption{\textbf{Additional qualitative comparisons on joint camera and object control (Part~1).}
  We compare our method against the baselines on multi-person scenes in a park (top) and on a snowy night street (bottom), with red boxes highlighting baseline artifacts.
  Object-level and spatially grouped baselines distort limb postures, misplace strides, or deform held props, whereas our part-level KPS control reproduces every subject's limb motion alongside the prescribed camera trajectory.}
  \label{fig:supp_joint1}
\end{figure}

\begin{figure}[!t]
  \centering
  \includegraphics[width=\linewidth]{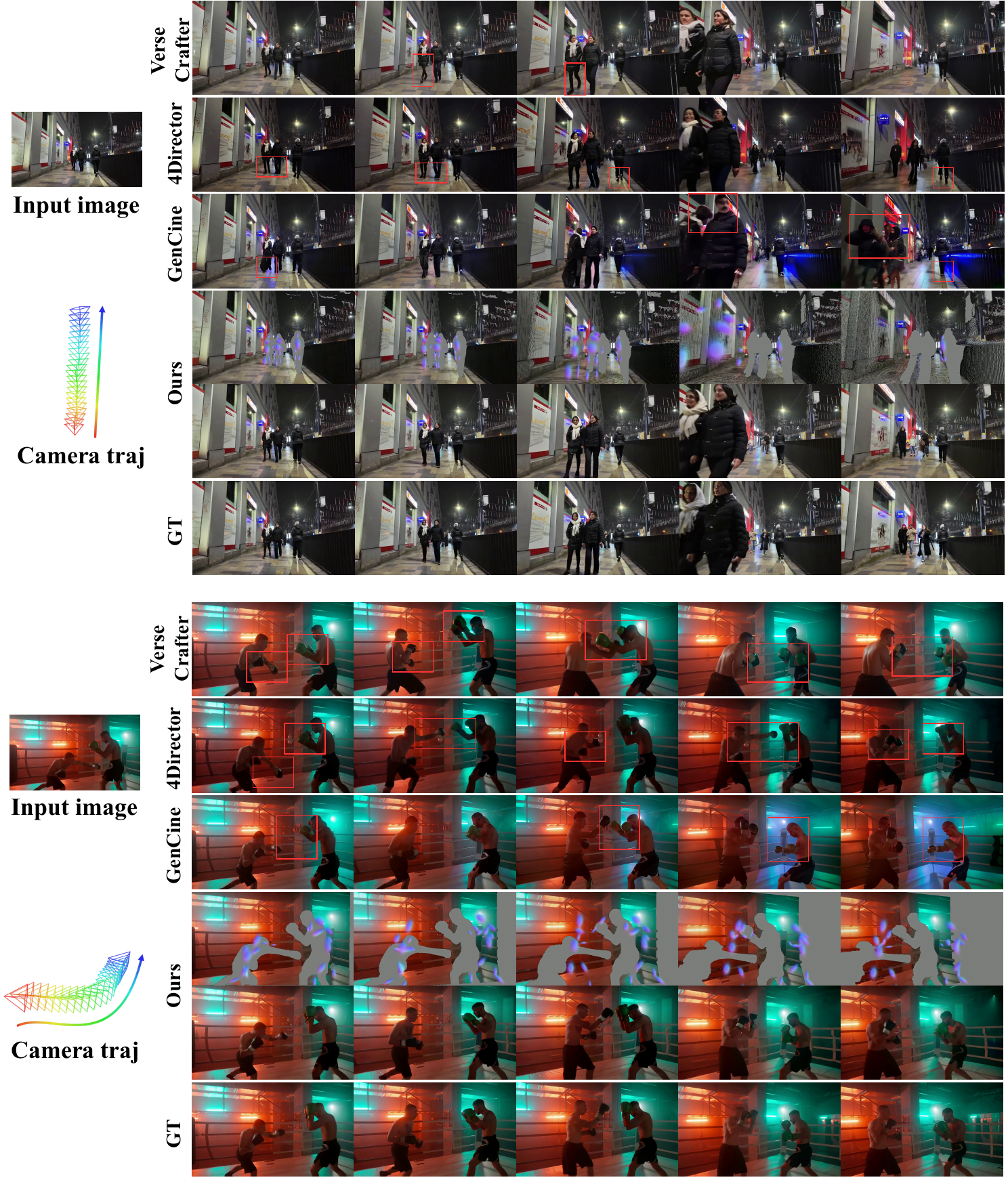}
  \caption{\textbf{Additional qualitative comparisons on joint camera and object control (Part~2).}
  On pedestrians walking along a night colonnade (top) and two sparring boxers under rapid articulation (bottom), red boxes highlight leg entanglement, close-up facial distortion, and inaccurate punches or glove placements in the baselines.
  By assigning an oriented rigid trajectory to each discovered part, our method preserves subject identity, walking strides, and fast punching poses closely matching the ground truth.}
  \label{fig:supp_joint2}
\end{figure}

\begin{figure}[!t]
  \centering
  \includegraphics[width=\linewidth]{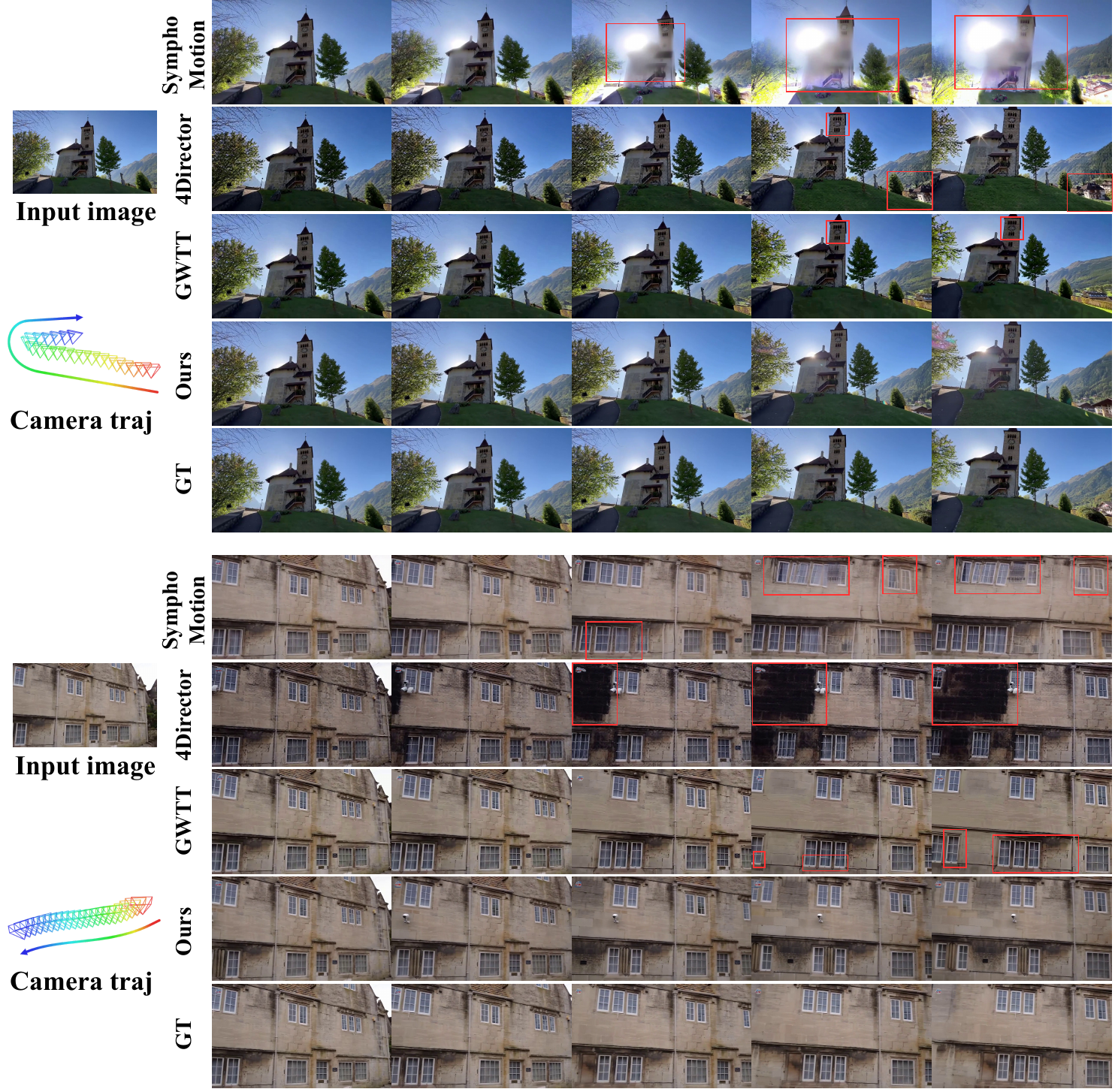}
  \caption{\textbf{Additional qualitative comparisons on independent camera control.}
  We compare the results on a hilltop church (top) and a stone building facade (bottom).
  Red boxes highlight severe glare blur and warped windows in SymphoMotion, missing dark patches and drifted structures in 4Director, and shifted tower framing or distorted window frames in GWTT, whereas our method preserves sharp geometry and consistent 3D parallax matching the ground truth.}
  \label{fig:supp_camera}
\end{figure}

\begin{figure}[!t]
  \centering
  \includegraphics[width=\linewidth]{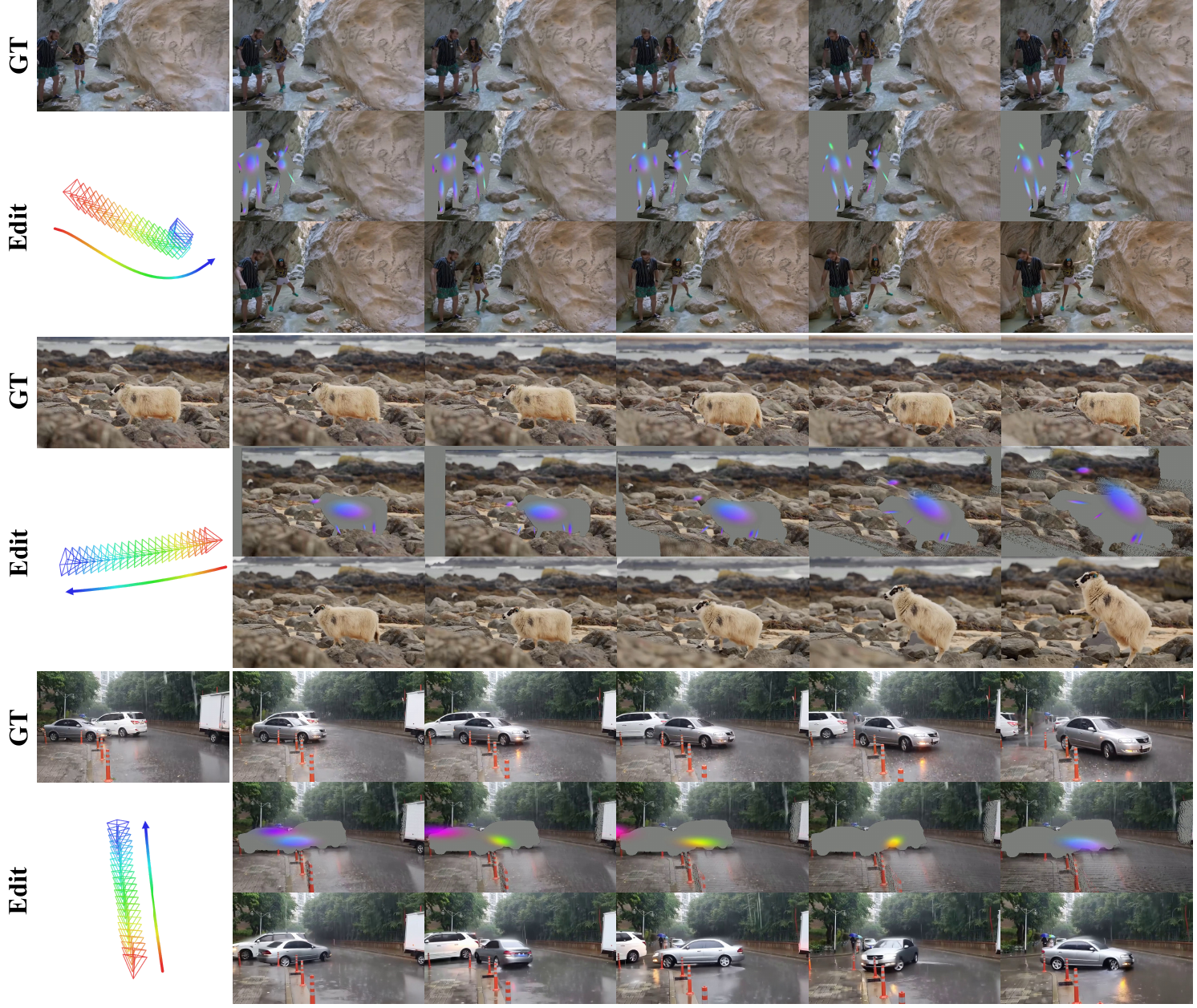}
  \caption{\textbf{Additional qualitative results on part-level editing.}
  For each scene, we show the source video (GT) alongside the edited camera trajectory, modified KPS control maps, and our generated frames (Edit).
  Without category-specific rigs or retraining, editing the rigid part and camera trajectories prompts the man to reach out and the girl to raise both arms overhead under a sweeping camera (top), makes the sheep rear up on its hind legs along the rocky shore (middle), and turns the silver sedan around on a wet road under a forward camera motion (bottom).}
  \label{fig:supp_edit}
\end{figure}

Following the evaluation order of the main paper, we present additional qualitative comparisons on joint camera and object control (\cref{fig:supp_joint1,fig:supp_joint2}), independent camera control (\cref{fig:supp_camera}), and part-level editing (\cref{fig:supp_edit}), using the same baselines and evaluation settings as in \cref{sec:compare,sec:editing}.

\paragraph{Joint camera and object control.}
\cref{fig:supp_joint1} compares multi-person scenes under moving cameras in a park and on a snowy night street, and \cref{fig:supp_joint2} evaluates articulated interactions with depth changes and fast limb motion along a nighttime colonnade and in a boxing ring.
VerseCrafter cannot steer individual limbs, 4Director twists body posture and head alignment, and both entangle the legs of the pedestrians approaching along the colonnade, while the spatially grouped handles of GenCine distort legs and strides, blur silhouettes and distort faces near the camera.
In the boxing ring, rapid punches and defensive guards exceed what coarse object transforms or spatial handles can encode, leaving gloves misplaced or blurred.
In contrast, KinePart tracks each torso and limb independently via oriented part ellipsoids, reproducing gestures, natural gaits, rapid punching poses and facial identity together with the background parallax along the camera path.

\paragraph{Independent camera control.}
\cref{fig:supp_camera} compares camera-only control on two static architectural scenes involving a curved pan past a hilltop church (top) and a lateral translation along a historic stone facade (bottom).
SymphoMotion suffers from heavy glare washout over the church bell tower and bends window frames across the masonry wall.
4Director introduces structural drift along the hillside buildings and produces a large dark artifact patch spreading across the stone facade.
Go-with-the-Track preserves sharper textures overall, yet exhibits framing drift around the bell tower roof and warps window mullions in the lower-right facade.
By anchoring generation on the static background point cloud lifted from metric depth and rendered along the exact target camera trajectory, KinePart keeps vertical lines straight, preserves regular window grids, and reproduces consistent 3D parallax matching the ground truth.

\paragraph{Part-level editing.}
\cref{fig:supp_edit} illustrates training-free joint editing of part motions and camera trajectories across humans, animals, and vehicles.
Because KinePart models each discovered component as an explicit oriented ellipsoid with its own continuous $\mathrm{SE}(3)$ trajectory, counterfactual motions can be authored directly without category-specific rigs or model fine-tuning while preserving appearance from the reference image.
In the canyon scene (top), editing the upper-limb trajectories together with a sweeping camera path prompts the man to extend his arm outward and the girl to raise both arms overhead, maintaining coherent cliff geometry and subject identity despite poses absent from the source clip.
Along the rocky coast (middle), pitching the sheep's torso ellipsoid upward during a lateral camera pan makes the animal rear onto its hind legs with plausible limb placement and wool texture.
On the rainy street (bottom), rotating the silver sedan's oriented ellipsoid under a forward camera motion turns the vehicle around on the wet asphalt; the principal-axis color coding conveys the large yaw rotation unambiguously, while the generator preserves wet-road reflections, traffic cones, and ambient lighting from the reference frame.

\section{Limitations and Future Work}
\label{sec:supp_limits}

\begin{figure}[!t]
  \centering
  \includegraphics[width=\linewidth]{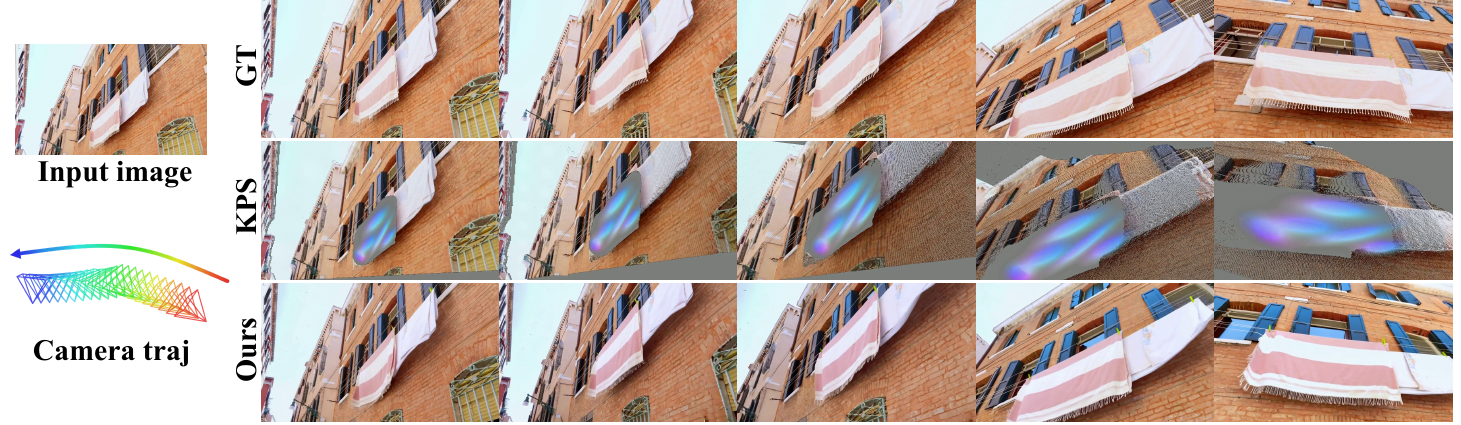}
  \caption{\textbf{Boundary case on non-rigid deformation.}
  For a hanging cloth rippling in the breeze outside a brick facade, KinePart accurately preserves the camera trajectory and building geometry, while our piecewise-rigid KPS approximates the soft fabric with coarse rigid ellipsoids.
  Consequently, fine continuous wrinkles and draping deformations along the fabric surface cannot be explicitly prescribed by the control signal and are left to the generative prior.}
  \label{fig:failure}
\end{figure}

KinePart makes part-level motion explicit by representing each object with rigid parts and rendering them over a scene anchored to a single reference frame, and these design choices also bring several limitations that point to directions for future research.

First, KPS models each discovered part as a rigid body moving in $\mathrm{SE}(3)$, so strongly non-rigid materials such as billowing fabrics, hair, or fluids violate its piecewise-rigid assumption.
In \cref{fig:failure}, KinePart preserves the brick facade and the camera motion, but approximates the hanging cloth with coarse rigid ellipsoids whose fine folds and ripples cannot be prescribed.
Small or subtle articulations, such as individual fingers or facial expressions, also fall below the clustering threshold and are absorbed into the hand or head part.

Second, KPS aligns the camera and the parts geometrically but imposes no explicit physical laws, collision avoidance, or contact constraints during editing or generation.
Under aggressive counterfactual edits, prescribed part trajectories may thus cause interpenetration, contact slip, or imperfect secondary dynamics, which the visual prior of the diffusion backbone has to reconcile.

Third, the scene appearance and the background point cloud $\mathcal{P}$ are anchored to a single reference frame $I$, so large camera orbits that expose unseen surfaces must rely on the generative prior to fill them in.
KPS recovery also depends on upstream depth, masks, and 3D point tracks, which can degrade under severe motion blur or long occlusions, and generation is limited to a fixed 81-frame window.

These limitations suggest several directions for future work.
First, adding low-dimensional non-rigid residuals or hierarchical multi-scale parts to the rigid ellipsoids could support soft-body dynamics and fine-grained hand or facial control.
Second, incorporating contact, joint-limit, and collision constraints, or adopting physics-guided post-training, could make counterfactual edits more physically plausible.
Finally, combining persistent multi-view scene memory with autoregressive rollouts and feed-forward part prediction from a single image would enable longer 4D simulation, larger viewpoint changes, and faster interactive authoring.

\end{document}